\documentclass{article} %
\usepackage{iclr2027_conference,times}

\usepackage{amsmath,amsfonts,bm}

\def\eqref#1{equation~\ref{#1}}

\def\1{\bm{1}}

\DeclareMathAlphabet{\mathsfit}{\encodingdefault}{\sfdefault}{m}{sl}
\SetMathAlphabet{\mathsfit}{bold}{\encodingdefault}{\sfdefault}{bx}{n}

\newcommand{\KL}{D_{\mathrm{KL}}}

\usepackage{hyperref}
\usepackage{url}

\usepackage{amsmath,amssymb,amsfonts}
\usepackage{mathtools}
\usepackage{amsthm}
\usepackage{graphicx}
\usepackage{xcolor}
\usepackage{subcaption}
\usepackage{natbib}
\usepackage{algorithm}
\usepackage{algpseudocode}
\usepackage{booktabs}
\usepackage[normalem]{ulem}
\usepackage{cleveref}
\usepackage{wrapfig}
\usepackage{tikz}
\usepackage{needspace}
\usetikzlibrary{arrows.meta}
\usepackage{colortbl}
\usepackage{placeins}

\newtheorem{definition}{Definition}

\renewcommand{\KL}{\mathrm{KL}}

\newcommand{\fx}{{\scriptsize$\times$}}
\newcommand{\vol}{\mathrm{vol}}

\title{Multi-Hop Attention Graph Sampling for\\Masked Diffusion LLMs}

\author{Harel Mendelman$^{1\dagger}$ \quad
Shaked Brody$^{2}$ \quad
Roi Ronen$^{2}$ \quad
Tsachi Blau$^{2}$ \quad
Niv Nayman$^{2}$ \\
\bfseries Shai Mazor$^{2\dagger}$ \quad
Ronen Talmon$^{1}$ \quad
Shahar Tsiper$^{2}$ \quad
Alona Golts$^{2}$ \\[0.5em]
{\normalfont $^{1}$Technion -- Israel Institute of Technology \quad $^{2}$Amazon Web Services, AGI}
}

\newcommand{\shaked}[1]{}
\newcommand{\tsachi}[1]{}
\newcommand{\alona}[1]{}
\newcommand{\harel}[1]{}
\newcommand{\niv}[1]{}
\newcommand{\roi}[1]{}
\newcommand{\shahar}[1]{}

\iclrfinalcopy %
\begin{document}

\maketitle
\lhead{}\renewcommand{\headrulewidth}{0pt}
{\renewcommand{\thefootnote}{}\footnotetext{$^{\dagger}$Work done during an internship/employment at Amazon.}}

\begin{abstract}

Masked Diffusion LLMs can accelerate language generation through parallel decoding, but unmasking incompatible token combinations can degrade quality. Recent attention-based dependency-aware samplers construct a graph where the masked positions are nodes and the edges correspond to direct attention map weights. Though achieving impressive acceleration, these consider only direct or single-hop relations in the graph, disregarding multi-hop connectivity. We introduce GRID -- \emph{Graph Resistance Independent Decoding} -- a training-free sampler that replaces the direct-edge coupling score with \emph{effective resistance}, a parameter-free connectivity measure that aggregates both direct and indirect routes between masked positions. To analyze how samplers perform on complex multi-hop graph structures, we introduce \emph{Dep-Bench}, a controlled benchmark with five datasets spanning four graph structures and known dependencies at varying depths. On Dep-Bench, GRID's advantage over direct-edge methods grows consistently with depth. On ParallelBench, a public benchmark focused on parallel decoding, GRID achieves up to $\times2$ decoding-step speedup over the fastest competing sampler, for a given quality threshold of $95\%$ of the category-level top-1 score. Finally, across 16 leading model and LLM reasoning benchmark combinations, GRID achieves $\times 3\text{–}10$ speedup over top-1 decoding and $7\text{–}11$\% improvement over the fastest competing sampler, at comparable accuracy. The combined results validate that multi-hop connectivity is a valuable and underutilized signal for dependency-aware parallel decoding.

\end{abstract}

\section{Introduction}
\label{sec:intro}

Masked diffusion models (MDMs) \citep{austin2021structured,lou2023discrete,sahoo2024simple,shi2024simplified,ou2025your} such as LLaDA~\citep{nie2026large,bie2025llada2} and Dream~\citep{ye2025dream} retain language modeling quality competitive with auto-regressive (AR) models, while offering high speedup potential through parallel decoding. In contrast to AR models that predict the next-token distribution, MDMs provide a conditional marginal distribution for each masked token at a given denoising step. Decoding multiple masked tokens in parallel implicitly approximates their joint conditional distribution by a factorized product of these per-token marginals. When the selected tokens are coupled, this approximation can lead to \emph{joint-marginal mismatch}~\citep{kim2026dapd,luo2026dawn}: each token may be plausible given the partially masked context, but the unmasked combination is misaligned. For instance, the response of $[m_1, m_2] = [\textit{Rome}, \textit{France}]$ to \textit{``$[m_1]$ is the capital of $[m_2]$''} is independently plausible but jointly incorrect. Identifying independent tokens to unmask in parallel thus becomes the main lever for speedup in diffusion-based samplers. 

\begin{figure}[t]
    \centering
    \includegraphics[width=\textwidth]{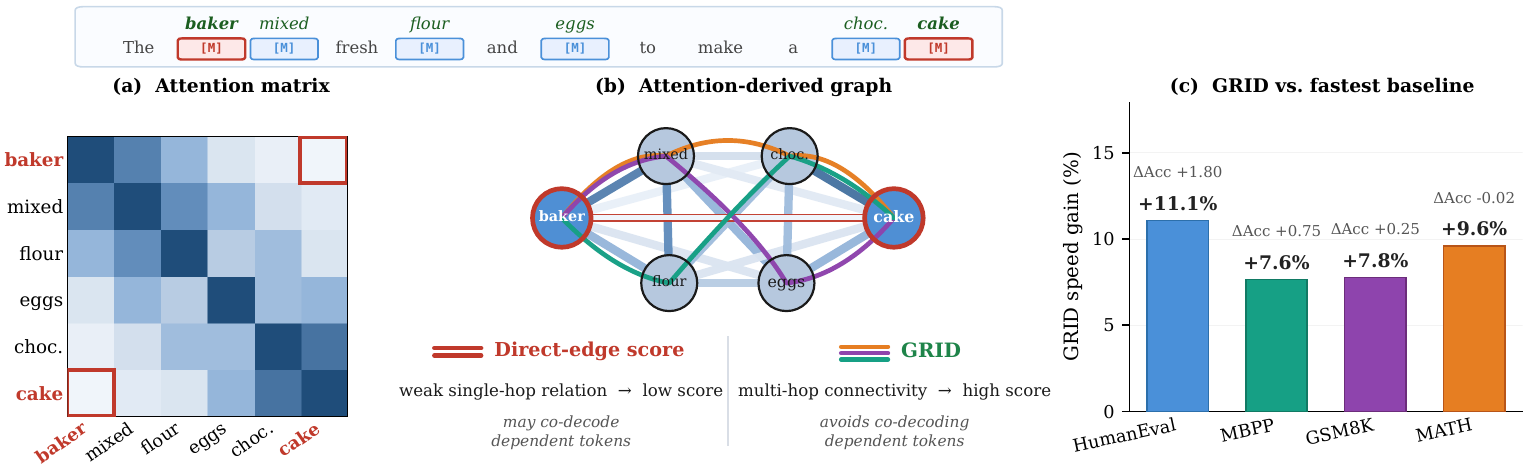}
    \caption{\textbf{GRID -- intuition and results highlights.} In the sentence above: the \emph{baker} and \emph{cake} nodes have a low direct-attention coupling score, as shown in \emph{(a)}, but looking at the dependency graph reveals additional strong multi-hop relations through intermediate edges. Our proposed sampler, GRID (\textbf{G}raph \textbf{R}esistance \textbf{I}ndependent \textbf{D}ecoding), offers a richer connectivity measure, considering both direct/single-hop and multi-hop relations in the graph. In \emph{(c)}, our training-free dependency-aware sampler, evaluated over 16 combinations of models and benchmarks, provides a considerable decoding speedup versus the fastest competitor at comparable accuracy.}
    \label{fig:teaser}
\end{figure}

Training-free diffusion samplers mostly utilize individual token signals \citep{wu2025fast,ben2026accelerated,kim2026klass,zhang2026leap,luxembourg2025plan}, such as confidence and entropy, to determine which tokens to simultaneously unmask. While providing increased speedup, these methods fail to model the pairwise relations between masked tokens, leading to degraded quality due to the joint-marginal mismatch. Subsequent dependency-aware samplers~\citep{azangulov2026parallel,ringel2026dependency} estimate the pairwise coupling between masked tokens using different proxies, one of them being the model's self-attention. Attention-derived methods, such as DAWN~\citep{luo2026dawn} and DAPD~\citep{kim2026dapd}, construct a graph where the nodes and edges correspond to masked tokens and their pairwise attention map values respectively. Weak direct edges suggest weaker coupling between the corresponding masked tokens, making those candidates for parallel decoding. Although improving quality over individual-token techniques, such dependency-aware samplers consider mostly direct single-hop relations in the graph, while disregarding complex multi-hop routes as shown in \Cref{fig:teaser} \emph{(a)--(b)}.

We suggest that multi-hop paths in the attention-derived graph carry relevant information about complex dependencies that direct edges lack (see \Cref{fig:teaser}\emph{(b)}), motivating a better proxy that captures broader graph connectivity. Effective resistance (ER), a parameter-free classical measure in graph theory~\citep{klein1993resistance}, models the graph as an electrical circuit where nodes that have multiple paths between them benefit from better electrical flow and lower effective resistance, and vice versa. We thus introduce \emph{GRID}---\textbf{G}raph \textbf{R}esistance \textbf{I}ndependent \textbf{D}ecoding---a training-free sampler that utilizes the normalized inverse ER on the attention-derived graph as a generalized multi-hop pairwise coupling score. Building on DAWN's confidence-guided selection procedure~\citep{luo2026dawn}, GRID uses its ER-based coupling score rather than direct attention edges to mitigate conflicts, then greedily selects a confidence-ordered independent set of masked tokens for parallel decoding. The complete procedure is given in \Cref{alg:grid}.

We first motivate inverse ER as a multi-hop connectivity proxy through its exact expansion into direct and multi-hop connectivity contributions (\Cref{sec:multihop}). We then introduce \emph{Dep-Bench}, a controlled benchmark with five datasets and four task-dependency structures whose dependencies are known by construction, enabling a controlled analysis as a function of dependency hop distance and structure (\Cref{sec:benchmark}). On Dep-Bench, GRID's advantage over direct-edge attention increases with dependency hop distance. We next evaluate on ParallelBench~\citep{kang2026parallelbench}, a public benchmark
for speed--quality trade-offs in parallel decoding. At a common quality
threshold of $95\%$ of the category-level top-1 score
(one-position-per-step decoding), GRID achieves up to $\times2$
decoding-step speedup over the fastest competing sampler across the three
categories (\Cref{sec:endtoend}). Finally, across four MDMs and four standard code and math benchmarks, GRID achieves the highest decoding speed for all $16$ model--task settings, improving over the fastest competing sampler by $7.6\%$--$11.1\%$ on average while maintaining comparable accuracy (\Cref{sec:endtoend}).

\section{Related Work}
\label{sec:related}

MDM parallelization can be tackled using two approaches, one that targets the model and trains it to provide fewer decoding steps, and the second that optimizes over inference-time sampling.
The works of Di4C~\citep{hayakawa2025distillation}, SDTT~\citep{deschenaux2025beyond},
Duo~\citep{sahoo2025duality}, FS-DFM~\citep{monsefi2025fs},
dParallel~\citep{chen2025dparallel}, and dUltra~\citep{chen2025dultra} belong to the first category, training or distilling models for improved parallel decoding. Differently, training-free samplers use signals such as confidence, entropy, prediction stability,
lookahead, or positional separation
\citep{wu2025fast,ben2026accelerated,kim2026klass,zhang2026leap,luxembourg2025plan},
without explicitly estimating pairwise compatibility between positions decoded
together.

Dependency-aware methods estimate such coupling directly.
PUNT~\citep{azangulov2026parallel} probes the model with additional forward
passes, while DEMASK~\citep{ringel2026dependency} trains a dependency predictor.
Among attention-based methods, DAWN~\citep{luo2026dawn} and DAPD~\citep{kim2026dapd} are particularly related: both use direct
attention-derived coupling between masked positions, with a key difference
being their selection procedure. CLAD~\citep{qi2026cluster} also derives
compatibility signals from self-attention. These methods, however, do not explicitly
aggregate connectivity through indirect paths in the attention-derived graph.
GRID instead uses effective resistance to aggregate both direct and indirect
connectivity. Appendix~\ref{app:related} provides additional discussion of
related acceleration methods.

\section{Pairwise Dependency and Multi-Hop Connectivity}
\label{sec:multihop}

\paragraph{Parallel decoding and pairwise dependency.}
Consider a MDM parameterized by $\theta$ at decoding step $t$, with a partially decoded sequence $x_t$ of length $N$. Let $M\subseteq\{1,\ldots,N\}$ denote the set of currently masked positions and $x^i$ the unknown token at position $i$. For each $i\in M$, the model provides the conditional marginal
\[
    \mathbf{p}_i = p_\theta(x^i\mid x_t).
\]
In parallel decoding, a set of positions $U\subseteq M$ is jointly committed using these per-position predictions, implicitly approximating their joint conditional distribution by a product of marginals,
\[
    p_\theta\!\left(\{x^i\}_{i\in U}\mid x_t\right)
    \;\approx\;
    \prod_{i\in U} p_\theta(x^i\mid x_t).
\]
This factorization is exact when the positions in $U$ are conditionally independent given $x_t$. When they are coupled, however, committing them simultaneously ignores information that one position could provide about another, potentially yielding mutually inconsistent predictions
\citep{kim2026dapd,luo2026dawn}.

For a pair of masked positions $i,j\in M$, this dependence can be probed by asking how the prediction at $i$ changes after revealing $j$. Following prior work \citep{ringel2026dependency,azangulov2026parallel}, let
\[
    \hat{x}^{\,j}=\arg\max_v p_\theta(x^j{=}v\mid x_t),
\]
where $\hat{x}^{\,j}$ is the highest probability token at position $j$ given decoding state $x_t$, and let $x_t^{+j}$ denote the state obtained by replacing the mask at $j$ with $\hat{x}^{\,j}$.

\begin{definition}[Counterfactual pairwise dependency]
\label{def:counterfactual}
For $i,j\in M$, define
\[
    K_{i\leftarrow j}
    \;\triangleq\;
    \KL\!\left(
        p_\theta(x^i\mid x_t)
        \;\middle\|\;
        p_\theta(x^i\mid x_t^{+j})
    \right),
\]
\end{definition}
where $\KL$ denotes the Kullback--Leibler divergence between $p_{\theta}(x^i)$, conditioned on given state $x_t$, before and after unmasking token $x^j$. A small $K_{i\leftarrow j}$ value means revealing $j$ has little effect on the prediction at $i$, while a large value indicates stronger dependence. Computing the full counterfactual dependency matrix is expensive, as it requires $|M|$ additional forward passes per decoding step, one for each $j\in M$. We therefore seek a dependency proxy that requires no additional forward passes.

\paragraph{Effective resistance as a pairwise coupling score.}

Effective resistance is a well-known connectivity measure in graph theory, inspired by electrical circuits~\citep{klein1993resistance}. Nodes that have multiple connecting paths through both single-hop and multi-hop connections promote improved electrical flow, and thus lead to low effective resistance. In the context of MDMs and attention-based sampling \citep{kim2026dapd,luo2026dawn}, a directed graph is obtained from the attention weights at each forward pass. We additionally symmetrize the directed attention weights by averaging the two directions, yielding a connected undirected weighted graph with symmetric, nonnegative adjacency matrix $\mathbf{A}$. Here, $A_{ij}$ denotes the weight of edge $\{i,j\}$, and $A_{ii}=0$. 

Let $R_{ij}$ denote the effective resistance between nodes $i$ and $j$. Denote the full vertex set by $V$, and let $S=V\setminus\{i,j\}$ denote the set after excluding nodes $i$ and $j$. Let $d_k=\sum_{v\in V}A_{kv}$ be the weighted degree of node $k$. The inverse ER can be expanded as (more detail in Appendix ~\ref{app:er-expansion}). \shaked{Remove "(more detail in Appendix C)."  - we already refer to this appendix at the end of the paragraph.}

\begin{equation}
\newcommand{\ubheight}{%
\vphantom{\sum_{k,\ell\in S}
\frac{A_{ik}A_{k\ell}A_{\ell j}}{d_kd_\ell}}%
}
R_{ij}^{-1}
= \underbrace{A_{ij}\ubheight}_{\text{1-hop}}
+ \underbrace{\sum_{k\in S}\frac{A_{ik}A_{kj}}{d_k}\ubheight}_{\text{2-hop}}
+ \underbrace{\sum_{k,\ell\in S}
\frac{A_{ik}A_{k\ell}A_{\ell j}}{d_kd_\ell}\ubheight}_{\text{3-hop}}
+ \underbrace{\cdots\ubheight}_{\text{4+ hops}} .
\label{eq:er-expansion}
\end{equation}
As can be seen, the first term captures the single-hop/direct connection between $i$ and $j$ and the subsequent terms capture the two-hop, three-hop and $N$-hop connectivity through intermediate nodes. Thereby, even if two nodes have a weak direct edge, as portrayed in the \emph{baker}--\emph{cake} pair in \Cref{fig:teaser}, inverse ER will still get a higher score contributed by multi-hop connectivity. Inverse ER can thus be a pairwise coupling score, where a high $R_{ij}^{-1}$, or equivalently low $R_{ij}$, corresponds to stronger connectivity between $i$ and $j$. A full derivation of the above expansion is included in Appendix~\ref{app:er-expansion}.

Note there exist other graph measures that incorporate direct and indirect route connections, such as Katz Similarity~\citep{katz1953new} and Heat Kernel~\citep{kondor2002diffusion}. An empirical comparison in Appendix~\ref{app:multihop-scores} between the three reveals they can all serve as effective pairwise dependency scores, but ER is more appealing as it can be used out-of-the-box without tuning extra hyper-parameters, whereas Katz and Heat Kernel require tuning an additional decay or time-scale parameter.

While the previously defined counterfactual dependency $K_{i\leftarrow j}$ is directional, effective resistance on the undirected attention-derived graph is symmetric. Nonetheless, this symmetry is better suited for pairwise co-decoding, which requires a single compatibility score for each pair of positions. Inverse ER captures multi-hop connectivity in the attention-derived graph and is used here as a proxy for the model's underlying pairwise dependency between positions. We validate this proxy against counterfactual dependency as a
model-grounded reference.

As with other attention-based samplers, the attention graph is only a structural proxy for dependencies between masked positions, rather than an exact representation of their underlying probabilistic relationships. Nevertheless, the following counterfactual experiment provides empirical evidence that inverse ER is a useful dependency proxy, while not guaranteeing joint consistency when multiple tokens are decoded together.

\paragraph{Counterfactual-dependency validation.}
\begin{wrapfigure}{R}{0.37\textwidth}
    \centering
    \vspace{-4mm}
    \includegraphics[width=\linewidth]{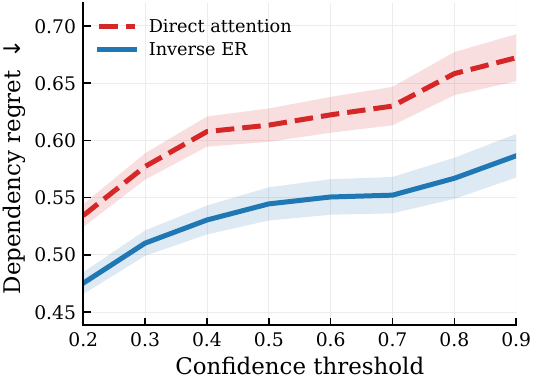}
    \caption{HumanEval with LLaDA-8B-Instruct. Shaded bands denote $\pm$SEM across
    diagnostic states.\shaked{y-axe label - why we have an arrow?}}
    \label{fig:setkl-main}
\end{wrapfigure}
To isolate the effect of the pairwise coupling score, we perform the following. At a given decoding state, we compute either direct-attention or inverse-ER scores over the same candidate masked positions, and use the same greedy rule
to select a set of four positions. We then evaluate the dependency within each selected set using the counterfactual dependency from Definition~\ref{def:counterfactual}. For a selected set $\mathcal{I}$, let $\mathcal{D}(\mathcal{I})$ denote the average over all pairwise symmetric
dependencies
$K^{\mathrm{sym}}_{ij}
=\tfrac{1}{2}(K_{i\leftarrow j}+K_{j\leftarrow i})$
among positions in $\mathcal{I}$. To measure how close the selected set is to the lowest-dependency candidate set, we define the \textit{normalized dependency regret}
\[
    \operatorname{Reg}(\mathcal{I})
    =
    \frac{\mathcal{D}(\mathcal{I})-\mathcal{D}_\star}
         {\mathcal{D}_{\mathrm{avg}}-\mathcal{D}_\star},
\]
where $\mathcal{D}_\star$ is the minimum over all candidate four-position sets and $\mathcal{D}_{\mathrm{avg}}$ is their mean. A normalized regret of zero is obtained for the optimal set, while one corresponds to the mean of a uniformly random candidate set. \Cref{fig:setkl-main} reports this
regret on the HumanEval dataset~\citep{chen2021evaluating} across different confidence thresholds. As can be seen, inverse-ER achieves lower regret at every evaluated threshold, and the same trend holds across the four standard code and math benchmarks evaluated in \Cref{sec:endtoend}. The full protocol and remaining results are provided in Appendix~\ref{app:setkl}.

\section{GRID: Effective-Resistance Parallel Decoding}
\label{sec:grid}

We instantiate the inverse-ER proxy of Section~\ref{sec:multihop} in a training-free parallel sampler, \emph{GRID} (\textbf{G}raph \textbf{R}esistance \textbf{I}ndependent \textbf{D}ecoding). GRID builds on DAWN's attention aggregation, sink filtering, and confidence-ordered greedy selection procedure~\citep{luo2026dawn}, replacing its direct-attention conflict rule with normalized inverse-ER coupling and a step-dependent coupling threshold. GRID thereby captures multi-hop relationships between masked positions. \Cref{alg:grid} summarizes one denoising step.

\paragraph{Graph construction.} \shahar{We need a connecting sentence explainig the relationship between the matrix A and the graph, the connection is not clear}
Following DAWN, we average attention across heads of the final four transformer layers and filter attention sinks. The sink filter suppresses positions that attract broadly high attention and can otherwise dominate pairwise scores. We then zero the diagonal and restrict the graph to the currently masked positions $M$. Let $\mathbf{A}\in\mathbb{R}^{|M|\times |M|}$ denote the resulting masked-position attention matrix. We symmetrize it by averaging the two directions\shahar{can we give one sentence of motivation why it's important to symmetrize}, $\mathbf{A}\leftarrow(\mathbf{A}+\mathbf{A}^{\top})/2$\shahar{the choice for average is not justified, why not a max function for instance? we should also mention again that it is symmetrized in order to facilitate the co-pair decoding, a practical design choice for added boost}, yielding a symmetric weighted adjacency matrix. Because attention is computed over the full sequence before this restriction, prompt tokens and already-unmasked positions still affect the attention weights, but are not retained as vertices in the resistance computation.

\paragraph{Effective-resistance computation.}
Before computing ER, we apply a modularity-based correction to remove the
degree-expected \alona{is this a common term?} background from the attention graph. For
$d_i=\sum_{j\in M}A_{ij}$ and
$\vol(\mathbf{A})=\sum_{i\in M}d_i$, define
\begin{equation}
    \widehat A_{ij}
    =
    \max\!\left(
        A_{ij}-\frac{d_i d_j}{\vol(\mathbf{A})},
        0
    \right).
    \label{eq:modularity}
\end{equation}
Here $d_i d_j/\vol(\mathbf{A})$ is the expected edge weight under the
weighted configuration-model null used in
modularity~\citep{newman2004finding,newman2004analysis}. The correction
retains only positive connectivity above this degree-expected background,
without introducing an additional tunable edge threshold. We use this
correction to prevent broadly connected, high-degree nodes from contributing
through many indirect paths and inflating the resulting pairwise coupling
under ER. We then compute ER on the denoised graph $\widehat{\mathbf{A}}$. Rather than evaluating the expansion in \Cref{eq:er-expansion} directly, we use the equivalent Laplacian
representation. Let $\mathbf{D}$ denote the degree matrix of $\widehat{\mathbf{A}}$, with $D_{ii}=\sum_j\widehat A_{ij}$, and define the
graph Laplacian $\mathcal{L}=\mathbf{D}-\widehat{\mathbf{A}}$. ER is then computed as
\begin{equation}
    R_{ij}
    =
    \mathcal{L}^{\dagger}_{ii}
    +
    \mathcal{L}^{\dagger}_{jj}
    -
    2\mathcal{L}^{\dagger}_{ij},
    \label{eq:er}
\end{equation}
where $\mathcal{L}^{\dagger}$ is the Moore--Penrose pseudoinverse.

\begin{algorithm}[t]
\caption{GRID: one denoising step}
\label{alg:grid}
\begin{algorithmic}[1]
\Statex \textbf{Input:} masked positions $M$, marginals
        $\{\mathbf{p}_i\}_{i\in M}$, attention maps
\Statex \textbf{Parameters:} block size $B$, thresholds
        $\tau_{\mathrm{high}},\tau_{\mathrm{low}}$, $q_0,\delta$
\State $\mathbf{A} \gets$ head- and layer-averaged, sink-filtered,
       symmetrized attention restricted to $M$
\State Form $\widehat{\mathbf{A}}$ by removing the degree-expected
       background from $\mathbf{A}$ via \Cref{eq:modularity}
\State Compute effective resistance $R_{ij}$ on
       $\widehat{\mathbf{A}}$ via \Cref{eq:er}
\State Compute pairwise couplings $q_{ij}$ and coupling threshold
       $q_t^\star$ via \Cref{eq:grid-score}
\State Select high-confidence positions
       $U\gets\{i\in M:
       \operatorname{conf}(i)\geq\tau_{\mathrm{high}}\}$
\State Form candidate set
       $C\gets\{i\in M\setminus U:
       \operatorname{conf}(i)\geq\tau_{\mathrm{low}}\}$
\State $S\gets$ greedily select non-conflicting positions from $C$
       in decreasing confidence order
\Statex \hspace{\algorithmicindent}
       subject to $q_{ij}\leq q_t^\star$ for all distinct $i,j\in S$
\State $U\gets U\cup S$
\If{$U=\varnothing$}
    \State $U\gets\{\arg\max_{i\in M}\operatorname{conf}(i)\}$
\EndIf
\State \Return $U$
\end{algorithmic}
\end{algorithm}

\paragraph{Effective-resistance coupling.}
GRID uses inverse-ER as a pairwise coupling score, where two candidates are deemed coupled if they surpass a given threshold. As positions are committed, the graph changes in size and overall edge-weight scale, so we instead compute the normalized coupling measure using the mean weighted degree $\bar d=\vol(\widehat{\mathbf{A}})/|M|$ and the step-dependent threshold $q_t^\star$
\begin{equation}
    q_{ij}=\frac{R_{ij}^{-1}}{\bar d},
    \qquad
    q_t^\star=q_0+\delta\left(1-\frac{|M|}{B}\right),
    \label{eq:grid-score}
\end{equation}
where $B$ is the block size, $|M|$ the current number of masked tokens, $q_0$ the initial coupling threshold, and $\delta$ controls how much the threshold increases as the block empties. Larger $q_{ij}$ indicates stronger coupling, and two candidate positions are treated as conflicting when $q_{ij}>q_t^\star$. The $\bar d$ normalization
removes uniform graph-scale drift across decoding steps. Appendix~\ref{app:degnorm} provides the corresponding scale-invariance
argument. As $|M|$ decreases, $q_t^\star$ increases from $q_0$ toward $q_0+\delta$, gradually relaxing the coupling criterion and allowing greater parallelism as more context becomes available.

\paragraph{Position selection.}
GRID follows DAWN's confidence-gated greedy selection procedure. Let $\operatorname{conf}(i)=\max_v[\mathbf{p}_i]_v$ denote the confidence of masked position $i$. Positions with $\operatorname{conf}(i)\geq\tau_{\mathrm{high}}$ are committed directly. From the remaining positions with $\operatorname{conf}(i)\geq\tau_{\mathrm{low}}$, GRID considers candidates in descending confidence order and greedily selects each candidate that does not conflict with any candidate already selected in this stage. If neither stage selects a position, GRID commits the most-confident masked position. Appendix~\ref{app:impl} provides the full implementation details.

\section{Results}
\label{sec:results}
We first introduce \emph{Dep-Bench}, a controlled benchmark whose
task-dependency structure is known by construction, allowing us to study how
decoding performance changes with dependency hop distance
(\Cref{sec:benchmark}). We then evaluate GRID on
ParallelBench~\citep{kang2026parallelbench} and on standard code and math
benchmarks across multiple MDMs (\Cref{sec:endtoend}).

\subsection{Dep-Bench: Controlled Dependency Benchmark}
\label{sec:benchmark}

\begin{figure}[t]
    \centering
    \includegraphics[width=\textwidth]{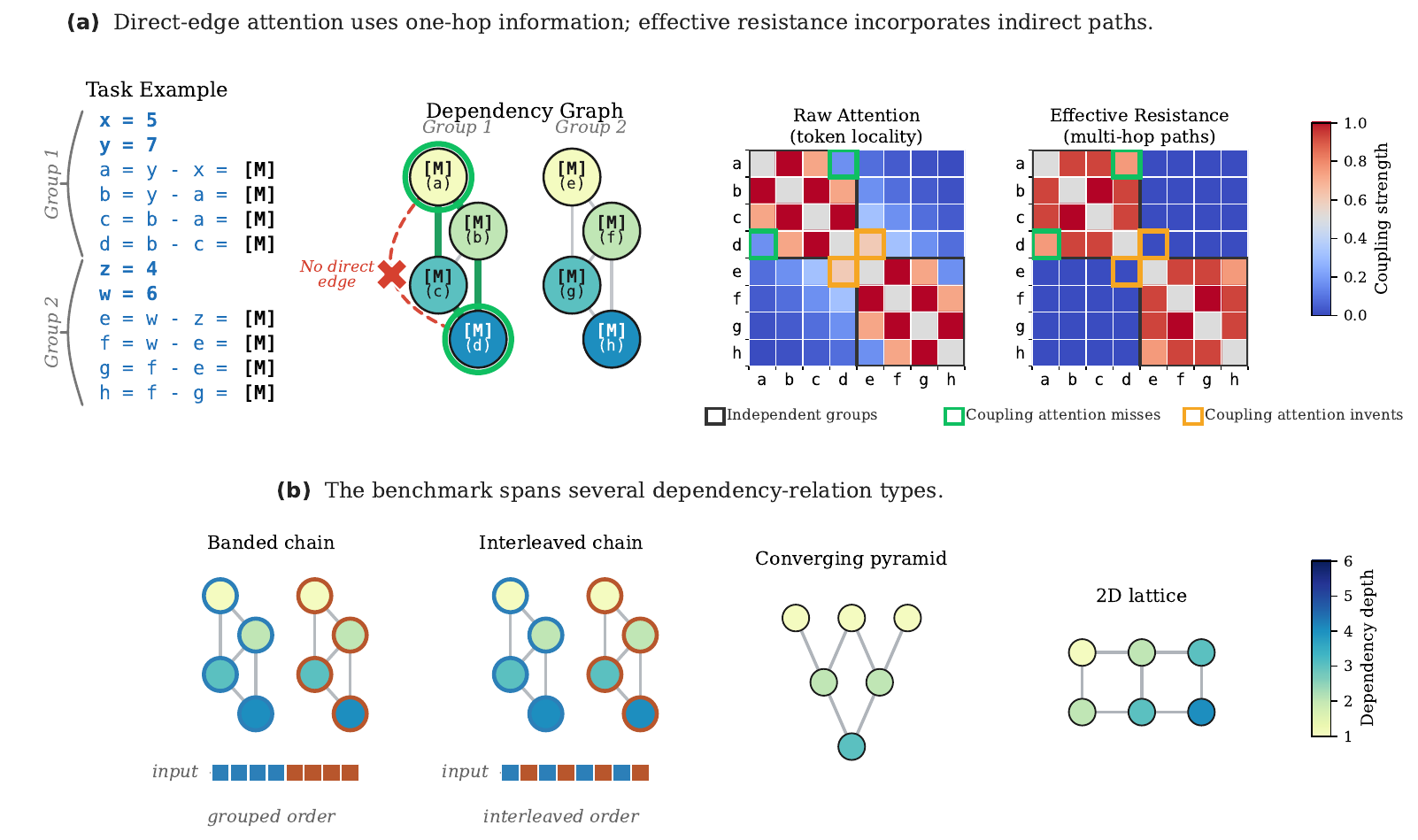}
    \caption{\textbf{Overview of Dep-Bench.} \emph{(a)} Illustrative arithmetic-chain example, its ground-truth dependency graph, and direct-attention versus inverse-ER coupling maps. The highlighted pair has no direct edge but is connected by multiple indirect paths. Appendix~\ref{app:datasets} shows the corresponding coupling maps computed from LLaDA-8B-Instruct's actual attention maps on a real Dep-Bench example.
    \emph{(b)} The four dependency structures used in the benchmark; node color denotes dependency depth.}
    \label{fig:overview}
\end{figure}

Standard end-to-end (E2E) benchmarks do not expose ground-truth dependency structures at controlled dependency depths, making it difficult to isolate how samplers handle multi-hop dependencies. We therefore introduce \emph{Dep-Bench}, a masked-infill benchmark with dependencies known by construction across four structures and controlled dependency depths (\Cref{fig:overview}). We use dependency depth to describe how far a masked position lies downstream in the known dependency graph. For example, in \Cref{fig:overview}\emph{(a)}, $a$ has depth $1$ because it depends only on the provided values $x=5$ and $y=7$, while $d$ has depth $4$. This enables direct analysis of whether multi-hop scoring improves over direct attention as dependency depth increases.

\begin{figure}[t]
    \centering
    \includegraphics[width=\textwidth]{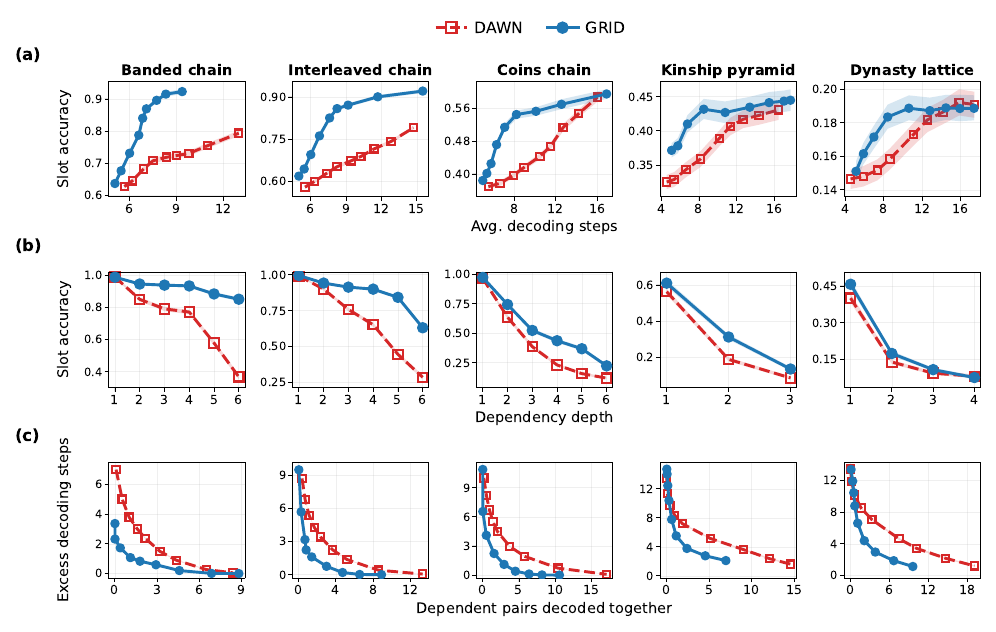}
    \caption{
    \textbf{Controlled DAWN--GRID comparison on Dep-Bench.}
    Results using LLaDA-8B-Instruct, with one dataset per column. \emph{(a)} Slot accuracy vs.\ average decoding steps across dependency-threshold sweeps. \emph{(b)} Slot accuracy versus dependency depth at a matched ${\approx}9$-step budget. \emph{(c)} Trade-off between dependent co-decoding and excess serialization across dependency-threshold sweeps. Shaded bands are $95\%$ bootstrap confidence intervals over examples.
    }
    \label{fig:bench}
\end{figure}

The five datasets vary in dependency structure, token layout, and surface
form, spanning banded and interleaved chains, a converging pyramid, and a
$2$D lattice (\Cref{fig:overview}). Each dataset contains $1500$ examples
with freshly sampled values and identifiers. Each example contains three
independent groups of six masked single-digit answers ($18$ in total), with
dependencies given by the dataset's known directed acyclic graph.
\Cref{app:datasets} gives the exact constructions and worked examples.

To isolate the dependency-scoring mechanism, we compare simplified variants
of GRID and DAWN~\citep{luo2026dawn} using the same confidence-ordered greedy
selection procedure but different dependency scores: direct attention-edge
coupling for DAWN and inverse ER for GRID. For each variant, we sweep its
dependency-score threshold, which controls the level of parallelism. We use
slot accuracy, the fraction of the $18$ masked answers predicted correctly,
to measure prediction quality. The controlled-comparison protocol is detailed
in Appendix~\ref{app:controlled}.

The controlled comparison shows that GRID improves the accuracy--steps
trade-off over DAWN, with a larger advantage at greater dependency depths,
while also incorrectly co-decoding fewer dependent pairs and requiring fewer
excess decoding steps. \Cref{fig:bench}\emph{(a)} shows that GRID
Pareto-dominates DAWN on all five datasets, achieving higher slot accuracy
across the evaluated decoding-step budgets. At a matched ${\approx}9$-step
budget, \Cref{fig:bench}\emph{(b)} shows that the two methods are comparable
at dependency depth $d=1$, but the gap increases with depth. On Banded Chain,
for example, accuracy at $d=6$ is $0.85$ for GRID versus $0.37$ for DAWN,
consistent with the multi-hop motivation of \Cref{sec:multihop}.
\Cref{fig:bench}\emph{(c)} evaluates decoding relative to the known Dep-Bench
dependency graph. The x-axis measures the mean number of dependent pairs
incorrectly co-decoded in the same step, and the y-axis measures the mean
number of decoding steps beyond the graph-implied minimum. The origin therefore
represents the optimal point, with zero dependent pairs incorrectly co-decoded
and zero excess decoding steps. GRID's curves lie closer to the origin across
all five datasets, indicating fewer dependent pairs incorrectly co-decoded and
fewer excess decoding steps.

\subsection{Decoding Performance on Public Benchmarks}
\label{sec:endtoend}

We evaluate GRID on the recently introduced ParallelBench~\citep{kang2026parallelbench} dataset, as well as on four standard code and math benchmarks: HumanEval~\citep{chen2021evaluating},
MBPP~\citep{austin2021program}, GSM8K~\citep{cobbe2021training}, and
MATH~\citep{hendrycks2021measuring}. We use the following MDMs throughout our evaluations: LLaDA-8B-Instruct~\citep{nie2026large}, LLaDA 1.5~\citep{zhu2026llada}, LLaDA 2 Mini (16B)~\citep{bie2025llada2}, and Dream-v0-Instruct-7B~\citep{ye2025dream}.

We compare against top-1 decoding (one position per step), EB-Sampler~\citep{ben2026accelerated}, Fast-dLLM~\citep{wu2025fast}, KLASS~\citep{kim2026klass}, DAWN~\citep{luo2026dawn},  CLAD~\citep{qi2026cluster} and PUNT~\citep{azangulov2026parallel}. We include PUNT only on the evaluations of the standard LLM benchmarks as they report TPS and speedup, accounting for the additional forward passes that PUNT requires, whereas ParallelBench reports only decoding steps. 
DAWN~\citep{luo2026dawn} and DAPD~\citep{kim2026dapd} both use direct attention-derived coupling between masked positions, differing primarily in their position-selection procedures. We use DAWN as the main direct-attention baseline, while DAPD is reported separately in Appendix~\ref{app:dapd} because its official implementation did not yield an accuracy-comparable operating point under our evaluation.

\paragraph{ParallelBench.}
\begin{wraptable}{R}{0.37\textwidth}
\centering
\caption{\textbf{ParallelBench matched-quality step speedup}
($\times$, $\uparrow$) over the fastest competing sampler.}
\label{tab:pb-summary}
\setlength{\tabcolsep}{3pt}
\begin{tabular*}{\linewidth}{@{\extracolsep{\fill}}lccc@{}}
\toprule
Category & $90\%$ & $95\%$ & $99\%$ \\
\midrule
Waiting Line & \fx1.02 & \fx1.06 & \fx0.98 \\
Text Writing & \fx1.57 & \fx2.02 & \fx1.95 \\
Puzzles      & \fx1.65 & \fx1.31 & \fx1.36 \\
\bottomrule
\end{tabular*}
\end{wraptable}
ParallelBench~\citep{kang2026parallelbench} contains $17$ tasks grouped into three categories: Waiting Line, Text Writing, and Puzzles. We merge the tasks within each category for category-level evaluation. For each sampler, we evaluate the parameter settings that control its speed--quality trade-off, applying each setting consistently across the entire category. At each quality target, we select the lowest-step setting that reaches the specified fraction of the category-level top-1 score (one-position-per-step decoding). We then compare GRID with the fastest competing sampler for each category and target. At the $95\%$ target, GRID achieves matched-quality decoding-step speedups of $\times1.06$ on Waiting Line, $\times2.02$ on Text Writing, and $\times1.31$ on Puzzles (\Cref{tab:pb-summary}). Additional protocol details, representative score--steps trade-offs, and robustness results are provided in Appendix~\ref{app:parallelbench}.

\paragraph{Standard code and math benchmarks.}
We follow DAWN's practice of tuning the hyper-parameters once per model on HumanEval, and applying the same configuration on the other three datasets. A one-at-a-time hyperparameter sensitivity analysis is provided in Appendix~\ref{app:param-sensitivity}, and full implementation details are given in Appendix~\ref{app:impl}. Results in \Cref{tab:grid} show that GRID attains the highest speedup in all $16$ model--benchmark settings. Averaged across models, its speed improvement over the fastest competing sampler ranges from $7.6\%$ to $11.1\%$, with mean accuracy changes of $+1.80$, $+0.75$, $+0.25$, and $-0.02$ on HumanEval, MBPP, GSM8K, and MATH, respectively (see \Cref{fig:teaser}\emph{(c)}). GRID also uses the fewest decoding steps among single forward-pass samplers in all $16$ settings. PUNT requires fewer nominal decoding steps in some settings, but uses additional model evaluations within each step, reducing throughput and speedup. DAWN is our closest structural baseline as we perform roughly the same confidence-guided position selection strategy, but replace the direct-attention coupling score with inverse-ER. Nevertheless, GRID achieves comparable accuracy with fewer decoding steps, across all 16 model-benchmark combinations. 

\begin{table}[t]
\centering
\caption{End-to-end parallel decoding on four benchmarks across four MDMs. We report task accuracy (Acc, $\uparrow$), decoding steps (Steps, $\downarrow$), tokens per second (TPS, $\uparrow$), and speedup over top-1 decoding (Speedup, $\uparrow$). Light-gray rows denote dependency-aware samplers
(DAWN, CLAD, PUNT, and GRID); PUNT uses additional model evaluations per decoding step. \textbf{Bold} marks the highest speedup in each model--benchmark setting, while \underline{underline} marks the second highest.}
\label{tab:grid}
\scriptsize
\setlength{\tabcolsep}{3pt}
\resizebox{\textwidth}{!}{%
\begin{tabular}{l cccc cccc cccc cccc}
\toprule
& \multicolumn{4}{c}{HumanEval} & \multicolumn{4}{c}{MBPP}
& \multicolumn{4}{c}{GSM8K} & \multicolumn{4}{c}{MATH} \\
\cmidrule(lr){2-5}\cmidrule(lr){6-9}\cmidrule(lr){10-13}\cmidrule(lr){14-17}
Method & Acc$\uparrow$ & Steps$\downarrow$ & TPS$\uparrow$ & Speedup$\uparrow$
& Acc$\uparrow$ & Steps$\downarrow$ & TPS$\uparrow$ & Speedup$\uparrow$
& Acc$\uparrow$ & Steps$\downarrow$ & TPS$\uparrow$ & Speedup$\uparrow$
& Acc$\uparrow$ & Steps$\downarrow$ & TPS$\uparrow$ & Speedup$\uparrow$ \\
\midrule

\multicolumn{17}{c}{\textbf{\textit{LLaDA-8B-Instruct}}} \\
\midrule

Top-1
& 42.1 & 256 & 5.90 & \fx1.00
& 42.0 & 256 & 2.07 & \fx1.00
& 78.7 & 256 & 2.06 & \fx1.00
& 32.9 & 256 & 2.85 & \fx1.00 \\

EB-Sampler
& 37.2 & 59.5 & 25.39 & \fx4.30
& 41.0 & 52.6 & 10.11 & \fx4.88
& 78.2 & 57.9 & 9.15 & \fx4.44
& 32.6 & 73.2 & 10.00 & \fx3.51 \\

Fast-dLLM
& 37.8 & 58.7 & 26.04 & \underline{\fx4.41}
& 42.0 & 51.5 & 10.23 & \underline{\fx4.94}
& 78.5 & 55.2 & 9.59 & \underline{\fx4.66}
& 32.0 & 71.8 & 10.19 & \underline{\fx3.58} \\

KLASS
& 39.6 & 104.9 & 14.5 & \fx2.46
& 41.0 & 91.1 & 5.8 & \fx2.80
& 74.6 & 101.0 & 5.2 & \fx2.52
& 31.6 & 121.0 & 6.1 & \fx2.14 \\

\addlinespace[0.45ex]

\rowcolor{black!7}
DAWN
& 36.6 & 58.8 & 25.52 & \fx4.33
& 41.3 & 53.7 & 9.93 & \fx4.80
& 77.6 & 55.5 & 9.29 & \fx4.51
& 32.3 & 72.6 & 9.93 & \fx3.48 \\

\rowcolor{black!7}
CLAD
& 37.8 & 60.0 & 25.27 & \fx4.28
& 41.6 & 52.7 & 9.92 & \fx4.79
& 79.3 & 55.5 & 9.30 & \fx4.51
& 31.7 & 72.8 & 9.91 & \fx3.48 \\

\rowcolor{black!7}
PUNT
& 39.6 & 53.6 & 5.55 & \fx0.94
& 39.8 & 44.1 & 2.11 & \fx1.02
& 75.9 & 54.9 & 1.94 & \fx0.94
& 33.3 & 64.5 & 2.29 & \fx0.80 \\

\rowcolor{black!7}
\textbf{GRID (ours)}
& 37.8 & 49.9 & 29.11 & \textbf{\fx4.93}
& 42.4 & 43.4 & 11.34 & \textbf{\fx5.48}
& 78.1 & 47.9 & 10.67 & \textbf{\fx5.18}
& 32.1 & 62.3 & 11.46 & \textbf{\fx4.02} \\

\midrule
\multicolumn{17}{c}{\textbf{\textit{LLaDA-1.5}}} \\
\midrule

Top-1
& 43.9 & 256 & 6.03 & \fx1.00
& 42.6 & 256 & 2.25 & \fx1.00
& 82.0 & 256 & 2.08 & \fx1.00
& 34.8 & 256 & 2.87 & \fx1.00 \\

EB-Sampler
& 37.2 & 58.3 & 26.49 & \fx4.39
& 40.2 & 56.4 & 10.38 & \fx4.61
& 80.7 & 57.4 & 9.30 & \fx4.47
& 33.4 & 70.9 & 10.36 & \fx3.61 \\

Fast-dLLM
& 36.6 & 55.3 & 27.75 & \underline{\fx4.60}
& 42.0 & 55.2 & 10.55 & \underline{\fx4.69}
& 81.2 & 54.9 & 9.70 & \underline{\fx4.66}
& 33.1 & 69.5 & 10.56 & \underline{\fx3.68} \\

KLASS
& 37.8 & 104.9 & 14.65 & \fx2.43
& 42.8 & 102.0 & 5.86 & \fx2.60
& 78.4 & 101.8 & 5.26 & \fx2.53
& 31.7 & 119.5 & 6.16 & \fx2.15 \\

\addlinespace[0.45ex]

\rowcolor{black!7}
DAWN
& 38.4 & 57.7 & 26.59 & \fx4.41
& 41.9 & 57.8 & 10.24 & \fx4.55
& 81.3 & 54.9 & 9.42 & \fx4.53
& 33.1 & 70.1 & 10.31 & \fx3.59 \\

\rowcolor{black!7}
CLAD
& 37.8 & 55.9 & 27.35 & \fx4.54
& 41.6 & 57.0 & 10.19 & \fx4.53
& 80.6 & 55.1 & 9.41 & \fx4.52
& 32.7 & 70.3 & 10.29 & \fx3.59 \\

\rowcolor{black!7}
PUNT
& 40.9 & 55.3 & 5.60 & \fx0.93
& 41.0 & 50.2 & 2.20 & \fx0.98
& 79.8 & 55.1 & 1.95 & \fx0.94
& 33.4 & 64.6 & 2.30 & \fx0.80 \\

\rowcolor{black!7}
\textbf{GRID (ours)}
& 40.2 & 51.1 & 29.31 & \textbf{\fx4.86}
& 40.8 & 49.4 & 11.34 & \textbf{\fx5.04}
& 81.1 & 49.8 & 10.30 & \textbf{\fx4.95}
& 33.0 & 63.8 & 11.25 & \textbf{\fx3.92} \\

\midrule
\multicolumn{17}{c}{\textbf{\textit{LLaDA 2 Mini (16B)}}} \\
\midrule

Top-1
& 77.4 & 426.3 & 1.19 & \fx1.00
& 68.3 & 164.9 & 0.91 & \fx1.00
& 92.3 & 178.3 & 0.84 & \fx1.00
& 42.7 & 426.7 & 0.97 & \fx1.00 \\

EB-Sampler
& 74.4 & 131.3 & 3.77 & \underline{\fx3.17}
& 63.5 & 59.9 & 2.44 & \fx2.69
& 90.8 & 74.3 & 2.06 & \underline{\fx2.44}
& 42.3 & 151.0 & 2.74 & \underline{\fx2.84} \\

Fast-dLLM
& 75.6 & 144.8 & 3.65 & \fx3.07
& 67.5 & 63.3 & 2.34 & \fx2.58
& 92.0 & 81.9 & 1.83 & \fx2.17
& 42.3 & 162.9 & 2.53 & \fx2.62 \\

KLASS
& 73.8 & 192.6 & 2.51 & \fx2.11
& 63.7 & 85.8 & 1.71 & \fx1.88
& 91.1 & 98.4 & 1.51 & \fx1.80
& 41.5 & 209.9 & 1.90 & \fx1.96 \\

\addlinespace[0.45ex]

\rowcolor{black!7}
DAWN
& 73.8 & 130.3 & 3.77 & \underline{\fx3.17}
& 64.9 & 56.5 & 2.50 & \underline{\fx2.75}
& 91.3 & 69.4 & 2.04 & \fx2.41
& 42.3 & 142.8 & 2.75 & \underline{\fx2.84} \\

\rowcolor{black!7}
CLAD
& 75.0 & 137.3 & 3.63 & \fx3.05
& 66.3 & 59.1 & 2.34 & \fx2.58
& 91.4 & 73.5 & 1.86 & \fx2.21
& 42.1 & 152.7 & 2.58 & \fx2.67 \\

\rowcolor{black!7}
PUNT
& 76.8 & 103.7 & 1.03 & \fx0.87
& 67.1 & 42.2 & 0.65 & \fx0.72
& 90.9 & 52.0 & 0.60 & \fx0.71
& 42.1 & 112.3 & 0.74 & \fx0.77 \\

\rowcolor{black!7}
\textbf{GRID (ours)}
& 76.8 & 110.5 & 4.65 & \textbf{\fx3.91}
& 65.1 & 48.5 & 2.80 & \textbf{\fx3.09}
& 91.7 & 61.7 & 2.26 & \textbf{\fx2.68}
& 41.9 & 126.1 & 3.10 & \textbf{\fx3.21} \\

\midrule
\multicolumn{17}{c}{\textbf{\textit{Dream-v0-Instruct-7B}}} \\
\midrule

Top-1
& 60.4 & 256 & 3.59 & \fx1.00
& 55.3 & 256 & 0.68 & \fx1.00
& 78.6 & 256 & 1.42 & \fx1.00
& 38.3 & 256 & 2.42 & \fx1.00 \\

EB-Sampler
& 54.3 & 65.6 & 12.87 & \fx3.58
& 51.8 & 31.1 & 5.46 & \fx8.03
& 78.5 & 59.3 & 6.25 & \fx4.40
& 38.1 & 81.3 & 7.76 & \fx3.21 \\

Fast-dLLM
& 57.3 & 70.8 & 11.95 & \fx3.33
& 54.4 & 33.5 & 5.13 & \fx7.54
& 77.9 & 62.9 & 5.88 & \fx4.14
& 38.2 & 86.9 & 7.24 & \fx2.99 \\

KLASS
& 58.5 & 108.6 & 6.48 & \fx1.81
& 59.6 & 55.5 & 3.16 & \fx4.65
& 75.0 & 111.3 & 3.09 & \fx2.18
& 35.2 & 129.9 & 3.78 & \fx1.56 \\

\addlinespace[0.45ex]

\rowcolor{black!7}
DAWN
& 54.3 & 60.7 & 13.67 & \fx3.81
& 52.9 & 26.8 & 6.21 & \fx9.13
& 77.0 & 51.8 & 6.67 & \fx4.70
& 37.8 & 71.4 & 8.31 & \fx3.43 \\

\rowcolor{black!7}
CLAD
& 54.3 & 60.6 & 14.59 & \underline{\fx4.06}
& 52.9 & 26.0 & 6.67 & \underline{\fx9.81}
& 76.4 & 48.3 & 7.31 & \underline{\fx5.15}
& 36.9 & 66.7 & 9.18 & \underline{\fx3.79} \\

\rowcolor{black!7}
PUNT
& 54.3 & 55.4 & 3.33 & \fx0.93
& 56.8 & 23.9 & 1.40 & \fx2.06
& 76.1 & 43.6 & 1.64 & \fx1.15
& 37.2 & 64.4 & 1.94 & \fx0.80 \\

\rowcolor{black!7}
\textbf{GRID (ours)}
& 55.5 & 54.7 & 15.25 & \textbf{\fx4.25}
& 56.5 & 25.0 & 6.71 & \textbf{\fx9.87}
& 77.0 & 45.7 & 7.61 & \textbf{\fx5.36}
& 37.2 & 61.7 & 9.81 & \textbf{\fx4.05} \\

\bottomrule
\end{tabular}%
}
\end{table}

\paragraph{Speed--quality analyses and ablations.}
To complement the single operating-point E2E results in \Cref{tab:grid}, we explore multiple speed-quality tradeoffs. On ParallelBench, we sweep all competing parallel samplers and compare them at category-level matched-quality targets. Using the same simplified GRID--DAWN comparison as in \Cref{sec:benchmark}, Appendix~\ref{app:controlled} repeats this analysis on the same four standard benchmarks as \Cref{tab:grid}, where GRID achieves a consistently stronger accuracy--steps frontier, with the advantage increasing at tighter decoding budgets. Appendix~\ref{app:ablation} isolates the added effect of modularity denoising alone, versus the entire inverse-ER coupling score. Finally, we evaluate the performance of alternative multi-hop graph connectivity measures in Appendix~\ref{app:multihop-scores}, specifically Katz similarity~\citep{katz1953new} and heat kernel~\citep{kondor2002diffusion}, and show they also improve over direct-edge attention, but with proper hyper-parameter tuning.

\section{Limitations}
\label{sec:limitations}

A common limitation shared with other attention-based samplers is that direct attention is only a proxy for true masked token dependency. Although the counterfactual-dependency validation in \Cref{fig:setkl-main} supports inverse ER as a useful dependency proxy across the evaluated benchmarks, this may not generalize to other tasks or settings. A second limitation is the loss of directionality -- while inverse-ER is symmetric, counterfactual dependency is directional. This may suffice for co-decoding which is naturally symmetric, but directional information may provide richer scheduling rules and further improve performance. We leave this direction for future work. Lastly, computational scaling is another limitation, as dense ER computation requires a Laplacian pseudoinverse at each decoding step and scales as $O(|M|^3)$. For a block size of $B=32$, used in all of our experiments, the additional cost overhead is only $0.4\%$, but becomes prohibitive in very large block sizes. An in-depth analysis is presented in Appendix~\ref{app:cost}.

\section{Conclusion}
\label{sec:conclusion}

We introduced GRID, a training-free parallel sampler for MDMs that uses effective resistance on an attention-derived graph to identify weakly coupled positions for parallel decoding. The exact expansion of inverse-ER into direct and multi-hop connectivity contributions provides a structural motivation for this proxy, while our proposed benchmark, Dep-Bench, enables controlled evaluation against known graph structures and dependency depths. Across the three categories of ParallelBench, GRID achieves up to $\times2$ decoding-step speedup over the fastest competing sampler, for a given quality threshold of $95\%$ of the category-level top-1 score. Finally, across four MDMs and four leading LLM reasoning benchmarks, GRID receives the highest speedup in all $16$ settings, improving over the fastest competing sampler by $7.6\%$-$11.1\%$ on average, while maintaining comparable accuracy. Together, these results support multi-hop connectivity as a useful signal for dependency-aware parallel decoding.

\subsection*{AI use statement}

In this work, we used generative AI tools solely for language polishing, improving readability, and minimal code editing for the experiments. We did not use generative AI tools to generate research ideas, develop the methodology, conduct experiments, or formulate scientific claims. We reviewed all AI-assisted text and code and verified that they accurately reflect the authors' intended meaning and experimental procedures. We take responsibility for the final content of this work, including text, claims or artifacts produced with the aid of generative AI.

\subsection*{Reproducibility statement}

GRID is specified in \Cref{sec:grid} and Algorithm~\ref{alg:grid}.
Appendix~\ref{app:datasets} specifies the Dep-Bench construction,
Appendix~\ref{app:setkl} provides the counterfactual-dependency validation,
Appendix~\ref{app:parallelbench} provides the ParallelBench protocol,
representative score--steps frontiers, and robustness analyses, and
Appendix~\ref{app:controlled} provides the controlled DAWN--GRID comparisons.
\Cref{app:impl,app:degnorm,app:ablation} provide additional implementation,
hyperparameter, normalization, and ablation details. Upon acceptance, we will
release the implementation code on GitHub, together with the scripts used to
generate Dep-Bench and the resulting datasets.

\bibliography{iclr2027_conference}
\bibliographystyle{iclr2027_conference}

\appendix
\crefalias{section}{appendix}
\crefname{appendix}{appendix}{appendices}
\Crefname{appendix}{Appendix}{Appendices}

\section{Benchmark Datasets}
\label{app:datasets}

All five datasets share one skeleton: three symbol-disjoint groups of $6$
answers each ($18$ masked answers per example), with all values in
$0$--$9$. Each answer is a single-digit combination (a signed sum, or the
last digit of a sum) of earlier values. The datasets vary the dependency
structure, token layout, and surface form.

Below, each representative prompt is paired with its ground-truth dependency
DAG. An arrow $u\!\to\!v$ denotes a \emph{direct} dependency: $v$ is computed
using $u$. Given values are shown as neutral nodes. Each colored
\texttt{[M]} in the prompt matches the border color of its corresponding
masked node in the graph. Colors indicate correspondence only, not dependency
depth. Only direct edges are drawn, so transitive dependencies appear as
multi-hop paths. Each graph shows one of the three independent groups in an
example. For the interleaved chain, gray lines mark prompt positions occupied
by the other two groups.

For the dependency-depth analysis in \Cref{fig:bench}\emph{(b)}, masked
positions with no masked predecessors are assigned depth $1$, and every other
masked position is assigned one plus the maximum depth of its masked
predecessors.

\definecolor{depOne}{RGB}{0,114,178}
\definecolor{depTwo}{RGB}{230,159,0}
\definecolor{depThree}{RGB}{0,158,115}
\definecolor{depFour}{RGB}{213,94,0}
\definecolor{depFive}{RGB}{204,121,167}
\definecolor{depSix}{RGB}{117,112,179}

\newcommand{\depBenchMask}[1]{%
    {\color{#1}\ttfamily\bfseries [M]}%
}
\newcommand{\depBenchOther}[1]{%
    \textcolor{black!48}{\textit{#1}}%
}

\tikzset{
  depseed/.style={
    draw=black!45,
    fill=black!4,
    text=black,
    rounded corners=1pt,
    minimum width=7.5mm,
    minimum height=4.5mm,
    inner xsep=2pt,
    inner ysep=1pt,
    font=\scriptsize\ttfamily
  },
  depans/.style args={#1}{
    draw=#1,
    fill=white,
    text=black,
    line width=0.9pt,
    rounded corners=1pt,
    minimum width=7.5mm,
    minimum height=4.5mm,
    inner xsep=2pt,
    inner ysep=1pt,
    font=\scriptsize\ttfamily
  },
  depedge/.style={
    -{Latex[length=1.1mm,width=0.8mm]},
    draw=black!55,
    line width=0.4pt,
    shorten <=0.5pt,
    shorten >=0.8pt
  }
}

\newcommand{\depBenchChainGraph}[8]{%
\begin{tikzpicture}[x=1.18cm,y=0.62cm]
  \node[depseed]         (s1) at (0.00,  0) {#1};
  \node[depseed]         (s2) at (1.55,  0) {#2};

  \node[depans=depOne]   (a1) at (0.46, -1) {#3};
  \node[depans=depTwo]   (a2) at (1.12, -2) {#4};
  \node[depans=depThree] (a3) at (0.46, -3) {#5};
  \node[depans=depFour]  (a4) at (1.12, -4) {#6};
  \node[depans=depFive]  (a5) at (0.46, -5) {#7};
  \node[depans=depSix]   (a6) at (1.12, -6) {#8};

  \draw[depedge] (s1) -- (a1);
  \draw[depedge] (s2) -- (a1);

  \draw[depedge] (s2) -- (a2);
  \draw[depedge] (a1) -- (a2);

  \draw[depedge] (a1) -- (a3);
  \draw[depedge] (a2) -- (a3);

  \draw[depedge] (a2) -- (a4);
  \draw[depedge] (a3) -- (a4);

  \draw[depedge] (a3) -- (a5);
  \draw[depedge] (a4) -- (a5);

  \draw[depedge] (a4) -- (a6);
  \draw[depedge] (a5) -- (a6);
\end{tikzpicture}%
}

\Needspace{18\baselineskip}
\paragraph{\emph{Arithmetic Banded Chain} (\texttt{arith\_banded}).}
Two seeds are given, and each answer is a signed sum of the
\emph{two immediately preceding} values. Thus every answer has two direct
parents, while later answers lie progressively farther from the seeds in the
dependency graph.

\smallskip
\noindent
\begin{minipage}[t]{0.60\linewidth}
\vspace{0pt}
{\scriptsize\bfseries Example prompt}\par
\vspace{0.4ex}
{\scriptsize\ttfamily\raggedright
bw = 6\par
gu = 6\par
bd = bw - gu = \depBenchMask{depOne}\par
gn = gu + bd = \depBenchMask{depTwo}\par
yk = bd + gn = \depBenchMask{depThree}\par
pn = gn - yk = \depBenchMask{depFour}\par
ux = yk + pn = \depBenchMask{depFive}\par
nr = ux - pn = \depBenchMask{depSix}\par
}
\end{minipage}%
\hfill
\begin{minipage}[t]{0.36\linewidth}
\vspace{0pt}
\centering
{\scriptsize\bfseries Ground-truth DAG}\par
\vspace{0.5ex}
\depBenchChainGraph{bw}{gu}{bd}{gn}{yk}{pn}{ux}{nr}
\end{minipage}

\smallskip
\noindent
The final answers therefore depend transitively on increasingly long paths
through earlier answers. The three groups are written as contiguous blocks.

\Needspace{20\baselineskip}
\paragraph{\emph{Arithmetic Interleaved Chain}
(\texttt{arith\_interleaved}).}
This dataset uses the same within-group computation, and therefore the same
ground-truth DAG, as \texttt{arith\_banded}. The difference is token layout:
answer lines from the three independent groups are interleaved round-robin,
placing directly dependent values farther apart in the prompt.

\smallskip
\noindent
\begin{minipage}[t]{0.60\linewidth}
\vspace{0pt}
{\scriptsize\bfseries Example prompt (one group highlighted)}\par
\vspace{0.4ex}
{\scriptsize\ttfamily\raggedright
bw = 6\par
gu = 6\par
\depBenchOther{... seed lines from the other groups ...}\par
bd = bw - gu = \depBenchMask{depOne}\par
\depBenchOther{... two other-group answer lines ...}\par
gn = gu + bd = \depBenchMask{depTwo}\par
\depBenchOther{... two other-group answer lines ...}\par
yk = bd + gn = \depBenchMask{depThree}\par
\depBenchOther{... two other-group answer lines ...}\par
pn = gn - yk = \depBenchMask{depFour}\par
\depBenchOther{... two other-group answer lines ...}\par
ux = yk + pn = \depBenchMask{depFive}\par
\depBenchOther{... two other-group answer lines ...}\par
nr = ux - pn = \depBenchMask{depSix}\par
}
\end{minipage}%
\hfill
\begin{minipage}[t]{0.36\linewidth}
\vspace{0pt}
\centering
{\scriptsize\bfseries Ground-truth DAG}\par
\vspace{0.5ex}
\depBenchChainGraph{bw}{gu}{bd}{gn}{yk}{pn}{ux}{nr}
\end{minipage}

\smallskip
\noindent
The graph is unchanged; only the positions of its nodes in the prompt are
spread apart by lines from the other independent groups. This isolates token
proximity from dependency structure.

\Needspace{16\baselineskip}
\paragraph{\emph{Kinship Pyramid} (\texttt{kinship\_lucky}).}
Four seed people are given, and each child's number is the sum of its
\emph{two named parents}. The dependency structure narrows layer by layer
($4\!\to\!3\!\to\!2\!\to\!1$), creating multiple routes from intermediate
nodes to later answers.

\smallskip
\noindent
\begin{minipage}[t]{0.66\linewidth}
\vspace{0pt}
{\scriptsize\bfseries Example prompt}\par
\vspace{0.4ex}
{\scriptsize\ttfamily\raggedright
Cal's is 6. Bud's is 6.\par
Ivo's is 0. Mel's is 4.\par
Fay, child of Cal and Bud, has lucky number \depBenchMask{depOne}.\par
Dar, child of Bud and Ivo, has lucky number \depBenchMask{depTwo}.\par
Ida, child of Ivo and Mel, has lucky number \depBenchMask{depThree}.\par
Yan, child of Fay and Dar, has lucky number \depBenchMask{depFour}.\par
Lux, child of Dar and Ida, has lucky number \depBenchMask{depFive}.\par
Rex, child of Yan and Lux, has lucky number \depBenchMask{depSix}.\par
}
\end{minipage}%
\hfill
\begin{minipage}[t]{0.31\linewidth}
\vspace{0pt}
\centering
{\scriptsize\bfseries Ground-truth DAG}\par
\vspace{0.4ex}
\begin{tikzpicture}[x=0.80cm,y=0.70cm]
  \node[depseed]         (cal) at (0.0,  0) {Cal};
  \node[depseed]         (bud) at (1.0,  0) {Bud};
  \node[depseed]         (ivo) at (2.0,  0) {Ivo};
  \node[depseed]         (mel) at (3.0,  0) {Mel};

  \node[depans=depOne]   (fay) at (0.5, -1) {Fay};
  \node[depans=depTwo]   (dar) at (1.5, -1) {Dar};
  \node[depans=depThree] (ida) at (2.5, -1) {Ida};

  \node[depans=depFour]  (yan) at (1.0, -2) {Yan};
  \node[depans=depFive]  (lux) at (2.0, -2) {Lux};

  \node[depans=depSix]   (rex) at (1.5, -3) {Rex};

  \draw[depedge] (cal) -- (fay);
  \draw[depedge] (bud) -- (fay);

  \draw[depedge] (bud) -- (dar);
  \draw[depedge] (ivo) -- (dar);

  \draw[depedge] (ivo) -- (ida);
  \draw[depedge] (mel) -- (ida);

  \draw[depedge] (fay) -- (yan);
  \draw[depedge] (dar) -- (yan);

  \draw[depedge] (dar) -- (lux);
  \draw[depedge] (ida) -- (lux);

  \draw[depedge] (yan) -- (rex);
  \draw[depedge] (lux) -- (rex);
\end{tikzpicture}
\end{minipage}

\Needspace{16\baselineskip}
\paragraph{\emph{Coins Chain} (\texttt{coins}).}
This dataset preserves the same width-two DAG as \texttt{arith\_banded}, but
expresses its dependencies through named entities in prose rather than
arithmetic equations. Each answer names the two source stalls from which it is
formed.

\smallskip
\noindent
\begin{minipage}[t]{0.60\linewidth}
\vspace{0pt}
{\scriptsize\bfseries Example prompt}\par
\vspace{0.4ex}
{\scriptsize\ttfamily\raggedright
Yale has price 6. Tad has price 6.\par
Lux, formed from Yale and Tad, has price \depBenchMask{depOne}.\par
Dar, formed from Tad and Lux, has price \depBenchMask{depTwo}.\par
Zoe, formed from Lux and Dar, has price \depBenchMask{depThree}.\par
Hal, formed from Dar and Zoe, has price \depBenchMask{depFour}.\par
Ida, formed from Zoe and Hal, has price \depBenchMask{depFive}.\par
Guy, formed from Hal and Ida, has price \depBenchMask{depSix}.\par
}
\end{minipage}%
\hfill
\begin{minipage}[t]{0.36\linewidth}
\vspace{0pt}
\centering
{\scriptsize\bfseries Ground-truth DAG}\par
\vspace{0.5ex}
\depBenchChainGraph{Yale}{Tad}{Lux}{Dar}{Zoe}{Hal}{Ida}{Guy}
\end{minipage}

\smallskip
\noindent
Thus \texttt{coins} and \texttt{arith\_banded} share the same dependency
topology while differing substantially in surface form.

\Needspace{18\baselineskip}
\paragraph{\emph{Dynasty Lattice} (\texttt{dynasty}).}
A top row and a left column of seed values are given. Each interior cell is
the sum of its \emph{north and west neighbours}, yielding a two-dimensional
lattice with multiple parallel routes between distant answers.

\smallskip
\noindent
\begin{minipage}[t]{0.60\linewidth}
\vspace{0pt}
{\scriptsize\bfseries Example prompt}\par
\vspace{0.4ex}
{\scriptsize\ttfamily\raggedright
North: Cal 6, Dar 0, Bud 4.\par
West: Ned 8, Dov 7.\par
Ada, fed by Cal (north) and Ned (west), has yield \depBenchMask{depOne}.\par
Len, fed by Dar (north) and Ada (west), has yield \depBenchMask{depTwo}.\par
Sol, fed by Ada (north) and Dov (west), has yield \depBenchMask{depThree}.\par
Pia, fed by Bud (north) and Len (west), has yield \depBenchMask{depFour}.\par
Ela, fed by Len (north) and Sol (west), has yield \depBenchMask{depFive}.\par
Rue, fed by Pia (north) and Ela (west), has yield \depBenchMask{depSix}.\par
}
\end{minipage}%
\hfill
\begin{minipage}[t]{0.36\linewidth}
\vspace{0pt}
\centering
{\scriptsize\bfseries Ground-truth DAG}\par
\vspace{0.5ex}
\begin{tikzpicture}[x=1.00cm,y=1.00cm]
  \node[depseed]         (cal) at (0.55,  0) {Cal};
  \node[depseed]         (dar) at (1.75,  0) {Dar};
  \node[depseed]         (bud) at (2.95,  0) {Bud};

  \node[depseed]         (ned) at (-0.65, -1.20) {Ned};
  \node[depseed]         (dov) at (-0.65, -2.40) {Dov};

  \node[depans=depOne]   (ada) at (0.55, -1.20) {Ada};
  \node[depans=depTwo]   (len) at (1.75, -1.20) {Len};
  \node[depans=depFour]  (pia) at (2.95, -1.20) {Pia};

  \node[depans=depThree] (sol) at (0.55, -2.40) {Sol};
  \node[depans=depFive]  (ela) at (1.75, -2.40) {Ela};
  \node[depans=depSix]   (rue) at (2.95, -2.40) {Rue};

  \draw[depedge] (cal) -- (ada);
  \draw[depedge] (dar) -- (len);
  \draw[depedge] (bud) -- (pia);

  \draw[depedge] (ned) -- (ada);
  \draw[depedge] (ada) -- (len);

  \draw[depedge] (ada) -- (sol);
  \draw[depedge] (dov) -- (sol);

  \draw[depedge] (len) -- (pia);
  \draw[depedge] (len) -- (ela);
  \draw[depedge] (sol) -- (ela);

  \draw[depedge] (pia) -- (rue);
  \draw[depedge] (ela) -- (rue);
\end{tikzpicture}
\end{minipage}

\smallskip
\noindent
Unlike the chain datasets, the lattice contains multiple distinct routes
between distant answers, providing a controlled setting in which indirect
connectivity is structurally prominent.

\begin{figure}[t]
    \centering
    \begin{subfigure}[t]{0.45\textwidth}
        \centering
        \includegraphics[width=\linewidth]
        {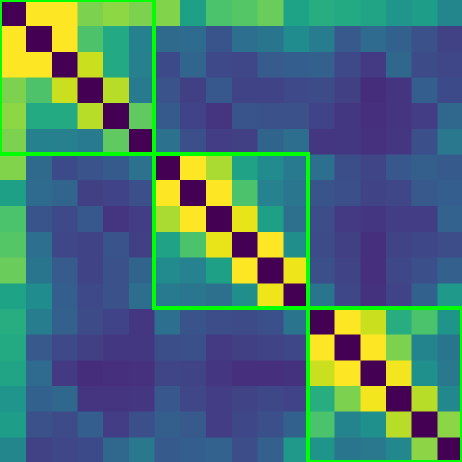}
        \caption{Direct attention}
    \end{subfigure}
    \hfill
    \begin{subfigure}[t]{0.45\textwidth}
        \centering
        \includegraphics[width=\linewidth]
        {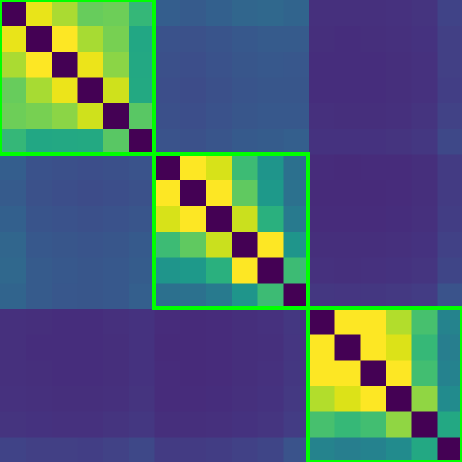}
        \caption{Inverse-ER coupling}
    \end{subfigure}

    \caption{\textbf{Coupling maps for a real Dep-Bench example.}
    Arithmetic Banded Chain example using LLaDA-8B-Instruct.
    Green boxes mark the three independent ground-truth dependency groups.
    \emph{(a)} Direct-attention coupling computed from the model's attention
    maps.
    \emph{(b)} Inverse-ER coupling computed from GRID's modularity-denoised
    attention graph. Compared with the direct-attention signal, inverse ER
    shows broader within-group coupling by incorporating indirect paths.}
    \label{fig:depbench-coupling}
\end{figure}

\FloatBarrier

\section{Validating the Coupling Measure Against Counterfactual KL}
\label{app:setkl}

To complement the structural analysis of Section~\ref{sec:multihop}, we
directly evaluate the coupling construction against the model's own
counterfactual dependency. On real prompts, we compute $K_{i\leftarrow j}$
(Definition~\ref{def:counterfactual}) by brute force and ask which coupling
construction, under one fixed selection rule, selects the most mutually
independent set of positions. Unlike Dep-Bench, whose dependency graph is
fixed by construction, this diagnostic uses the model itself as the
dependency reference. It therefore isolates the coupling
construction---the ingredient that distinguishes GRID's ER-based coupling
from direct-attention coupling---from the rest of the decoding procedure.

\paragraph{Protocol.}
We run up to $210$ prompts per benchmark (HumanEval has only $164$) with
LLaDA-8B-Instruct on the same four benchmarks as Table~\ref{tab:grid} (HumanEval,
MBPP, GSM8K, MATH). For each length-$256$ generation, we process the
length-$32$ generation blocks in order and record at most three diagnostic
states per block. At each state, we take up to $12$ of the still-masked
positions in the current block, uniformly subsampling $12$ when more remain.
For that state we build the reference dependency matrix by brute force: for
each sampled position $j$ we unmask \emph{only} $j$ to its argmax token and
re-run the model, recording
$K_{i\leftarrow j} = \KL\big(p_\theta(x^i\mid x_t)\,\|\,p_\theta(x^i\mid
x_t^{+j})\big)$ at every other sampled position $i$
(Definition~\ref{def:counterfactual}, one forward pass per sampled position).
Since co-decoding commits an unordered pair, the reference target is the
symmetrized coupling
\[
    K^{\mathrm{sym}}_{ij}
    \;=\;
    \tfrac{1}{2}\big(K_{i \leftarrow j} + K_{j \leftarrow i}\big),
\]
against which both measures are scored. Being built directly from $K$, it is
available only in this diagnostic and is never used by a sampler at inference.

After recording each state, we advance it independently of the compared
measures by committing the two sampled positions with the smallest row sums of
$K^{\mathrm{sym}}$, using their current argmax predictions. After at most three
analyzed states, we proceed to the next block; positions not committed in
earlier blocks remain masked. Thus, both coupling measures are evaluated on
the same method-independent sequence of partially decoded states rather than
on trajectories induced by either measure.

The candidate set at threshold $\tau$ is the sampled positions with confidence
$\geq\tau$, swept over $\tau\in\{0.2,0.3,\ldots,0.9\}$. We compare two coupling
scores: the \emph{attention-edge} score, which uses the pair's direct edge, and
GRID's normalized inverse-ER score $q_{ij}$, computed on the
modularity-denoised graph $\widehat{\mathbf{A}}$. For the ER computation, the
graph contains all positions still masked up to the end of the current block,
while selection is restricted to the sampled current-block positions. Each
measure then greedily builds a size-$4$ set on its own score---seeded at the
position of lowest total coupling, then repeatedly adding the position of
smallest summed coupling to those already chosen. This is a minimum-coupling
analogue of the independent-set selection in
Sections~\ref{sec:benchmark} and~\ref{sec:grid}; the selection rule is kept
identical so that the coupling construction is the only method-dependent
ingredient.

\paragraph{Metric.}
For a selected set $\mathcal{I}$, let $\mathcal{D}(\mathcal{I})$ denote the
mean pairwise $K^{\mathrm{sym}}$ among its positions, where lower values
indicate greater mutual independence. To make states comparable, we report
the normalized dependency regret
\[
    \operatorname{Reg}(\mathcal{I})
    =
    \frac{\mathcal{D}(\mathcal{I})-\mathcal{D}_\star}
         {\mathcal{D}_{\mathrm{avg}}-\mathcal{D}_\star},
\]
where $\mathcal{D}_\star$ is the minimum over all candidate $k$-subsets and
$\mathcal{D}_{\mathrm{avg}}$ is their mean. With at most $12$ sampled
positions and $k=4$, there are at most $\binom{12}{4}=495$ subsets per state,
so both quantities are computed exhaustively. Thus, $0$ is the best-possible
$k$-subset, while $1$ corresponds to the mean for a uniformly random
$k$-subset. Lower is better. A state contributes to threshold $\tau$ only when
at least $k{+}1=5$ of its sampled positions clear $\tau$, ensuring a
nontrivial choice among $k$-subsets. Stricter thresholds leave fewer
qualifying states, from ${\sim}3600$ states at the loosest threshold to
${\sim}200$ at the strictest.

\begin{figure}[t]
    \centering
    \begin{subfigure}[t]{0.49\textwidth}
        \centering
        \includegraphics[width=\textwidth]{figs/setkl_humaneval.pdf}
        \caption{HumanEval}
    \end{subfigure}
    \hfill
    \begin{subfigure}[t]{0.49\textwidth}
        \centering
        \includegraphics[width=\textwidth]{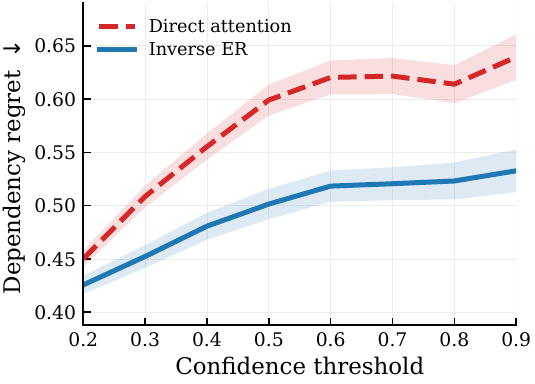}
        \caption{MBPP}
    \end{subfigure}

    \vspace{2mm}
    \begin{subfigure}[t]{0.49\textwidth}
        \centering
        \includegraphics[width=\textwidth]{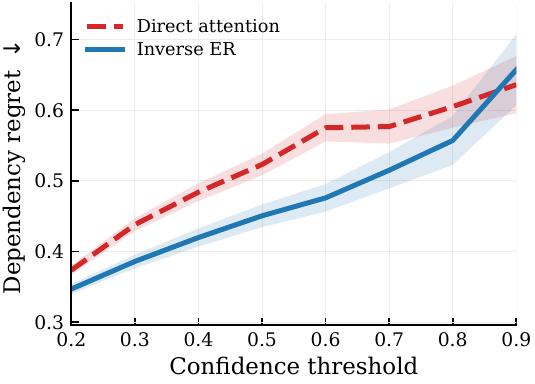}
        \caption{GSM8K}
    \end{subfigure}
    \hfill
    \begin{subfigure}[t]{0.49\textwidth}
        \centering
        \includegraphics[width=\textwidth]{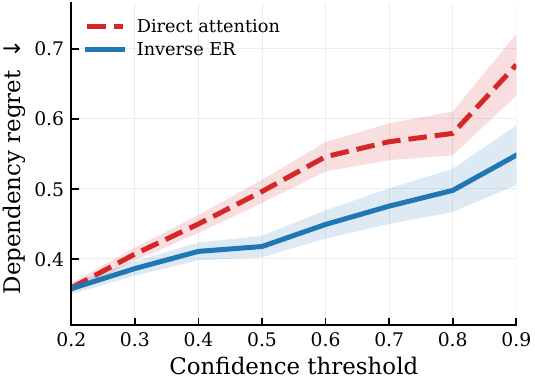}
        \caption{MATH}
    \end{subfigure}
    \caption{Normalized dependency regret vs.\ confidence threshold $\tau$ on four
    benchmarks (LLaDA-8B-Instruct). Lower is better. $0$ corresponds to the
    lowest-dependency candidate $k$-subset, while $1$ corresponds to the mean of a
    uniformly random candidate $k$-subset. Each panel compares direct-attention and
    inverse-ER coupling under the same minimum-coupling selection rule. Shaded
    bands denote $\pm$SEM across diagnostic states. Inverse-ER coupling yields
    lower regret at every threshold on all four benchmarks.}
    \label{fig:setkl}
\end{figure}

\paragraph{Result.}
Across all four datasets and all eight thresholds (Figure~\ref{fig:setkl}),
inverse-ER coupling yields lower normalized regret than direct-attention
coupling at every point---the gap is $0.01$--$0.11$ in normalized units
(mean ${\approx}0.07$). Because the two curves use the same reference
$K^{\mathrm{sym}}$, candidate sets, and selection rule and differ only in the
coupling construction, the comparison isolates that construction from the
rest of the sampler. $\mathcal{D}_\star$ is computed by exhaustively evaluating all candidate
subsets using $K^{\mathrm{sym}}$, and both measures remain above zero regret
in the reported results. The relevant result
is their consistent ordering: inverse ER has lower regret at every threshold,
consistent with the multi-hop motivation of Section~\ref{sec:multihop} and
with Dep-Bench (Section~\ref{sec:benchmark}) under a distinct model-grounded
reference. Thus, the advantage appears at the level of the coupling construction,
independently of the full sampler.

\paragraph{Pairwise ranking agreement with counterfactual KL.}
To directly assess how well each coupling score captures pairwise dependency, we additionally measure its Spearman rank correlation with symmetric counterfactual KL, using the same saved diagnostic states as the preceding experiment. At each state and confidence threshold $\tau$, we compute the correlation over all unordered pairs of sampled positions with confidence at least $\tau$, requiring at least five eligible positions as in the regret analysis. Correlations are computed within each state and averaged across states, with the same candidate pairs for both methods.

\begin{figure}[t]
    \centering
    \begin{subfigure}[t]{0.49\textwidth}
        \centering
        \includegraphics[width=\linewidth]{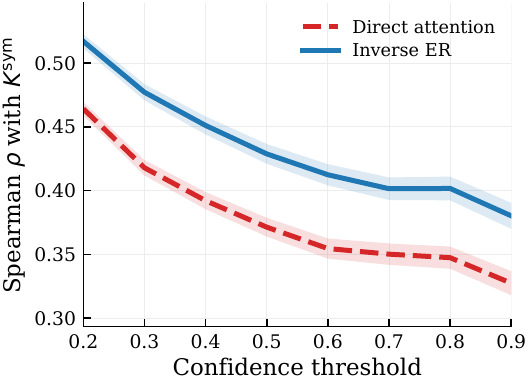}
        \caption{HumanEval}
    \end{subfigure}
    \hfill
    \begin{subfigure}[t]{0.49\textwidth}
        \centering
        \includegraphics[width=\linewidth]{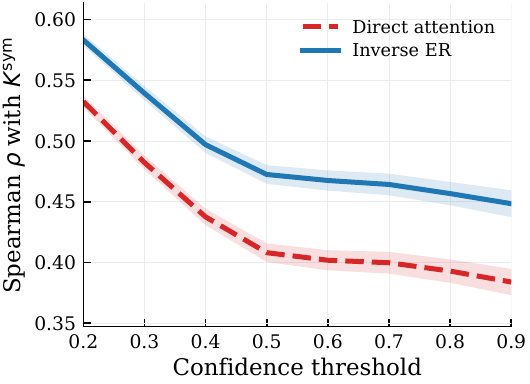}
        \caption{MBPP}
    \end{subfigure}

    \vspace{2mm}
    \begin{subfigure}[t]{0.49\textwidth}
        \centering
        \includegraphics[width=\linewidth]{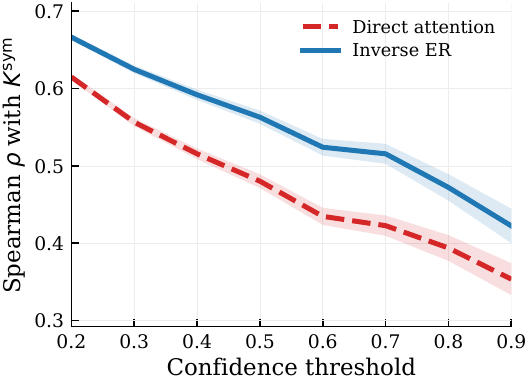}
        \caption{GSM8K}
    \end{subfigure}
    \hfill
    \begin{subfigure}[t]{0.49\textwidth}
        \centering
        \includegraphics[width=\linewidth]{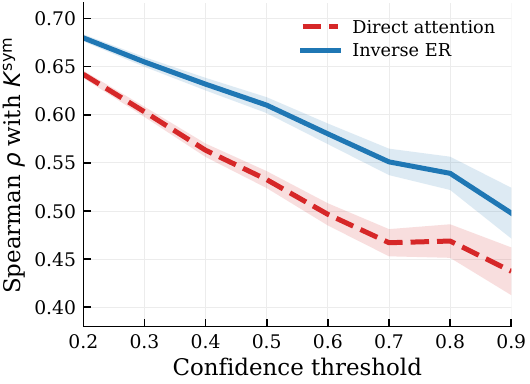}
        \caption{MATH}
    \end{subfigure}
    \caption{\textbf{Pairwise dependency ranking against counterfactual KL.}
    Mean per-state Spearman correlation between symmetric counterfactual KL and either direct-attention or GRID's inverse-ER coupling score, across confidence thresholds on LLaDA-8B-Instruct. Higher is better. Shaded bands denote $\pm$SEM across diagnostic states. Inverse ER achieves higher correlation at every evaluated threshold on all four benchmarks.}
    \label{fig:setkl-spearman}
\end{figure}

Across all four benchmarks and eight confidence thresholds, inverse ER achieves higher Spearman correlation than direct attention. The paired correlation differences have strictly positive 95\% confidence intervals under bootstrap resampling clustered by prompt, supporting the improved ranking of candidate token dependencies.

\FloatBarrier
\section{Derivation of the Effective-Resistance Expansion}
\label{app:er-expansion}

We derive \Cref{eq:er-expansion}. Consider a connected undirected weighted
graph on vertex set $V$ with symmetric, nonnegative adjacency matrix
$\mathbf{A}$ and $A_{uu}=0$. Fix distinct nodes $i$ and $j$, let
$T=\{i,j\}$ and $S=V\setminus T$, and define the full weighted degrees
$d_u=\sum_{v\in V}A_{uv}$. Let
$\mathbf{D}=\operatorname{diag}(d_u)$ and
$\mathcal{L}=\mathbf{D}-\mathbf{A}$.

Partition the Laplacian according to the terminal vertices $T$ and the
intermediate vertices $S$:
\[
\mathcal{L}
=
\begin{bmatrix}
    \mathcal{L}_{TT} & \mathcal{L}_{TS} \\
    \mathcal{L}_{ST} & \mathcal{L}_{SS}
\end{bmatrix}.
\]
Since the graph is connected and $T$ is nonempty,
$\mathcal{L}_{SS}$ is nonsingular. Eliminating the intermediate vertices
gives the two-terminal Schur complement
\[
\mathcal{L}_{\mathrm{red}}
=
\mathcal{L}_{TT}
-
\mathcal{L}_{TS}
\mathcal{L}_{SS}^{-1}
\mathcal{L}_{ST}.
\]
This reduction preserves the effective resistance between $i$ and $j$.
The reduced two-node graph therefore has edge weight $R_{ij}^{-1}$, so its
Laplacian is
\[
\mathcal{L}_{\mathrm{red}}
=
R_{ij}^{-1}
\begin{bmatrix}
    1 & -1\\
    -1 & 1
\end{bmatrix}.
\]
Using
$\mathcal{L}_{ij}=-A_{ij}$,
$\mathcal{L}_{iS}=-\mathbf{A}_{iS}$, and
$\mathcal{L}_{Sj}=-\mathbf{A}_{Sj}$, the off-diagonal entry gives
\begin{equation}
    R_{ij}^{-1}
    =
    A_{ij}
    +
    \mathbf{A}_{iS}
    \mathcal{L}_{SS}^{-1}
    \mathbf{A}_{Sj}.
    \label{eq:er-schur}
\end{equation}

Let
$\mathbf{D}_S=\operatorname{diag}(d_k)_{k\in S}$, where each $d_k$ is the
full weighted degree in the original graph. Then
\[
\mathcal{L}_{SS}
=
\mathbf{D}_S-\mathbf{A}_{SS}
=
\mathbf{D}_S
\left(
    \mathbf{I}-\mathbf{D}_S^{-1}\mathbf{A}_{SS}
\right).
\]
Define
\[
    \mathbf{Q}
    =
    \mathbf{D}_S^{-1}\mathbf{A}_{SS}.
\]
Since $\mathbf{Q}=\mathbf{D}_S^{-1}\mathbf{A}_{SS}$, it is substochastic.
Because the graph is connected, every node in $S$ can reach the terminal set
$T$, which implies $\rho(\mathbf{Q})<1$. Hence
\[
    (\mathbf{I}-\mathbf{Q})^{-1}
    =
    \sum_{m=0}^{\infty}\mathbf{Q}^{m},
\]
and therefore
\[
\mathcal{L}_{SS}^{-1}
=
\sum_{m=0}^{\infty}
\left(
    \mathbf{D}_S^{-1}\mathbf{A}_{SS}
\right)^m
\mathbf{D}_S^{-1}.
\]
Substituting into \Cref{eq:er-schur} gives
\[
\begin{aligned}
R_{ij}^{-1}
={}&
A_{ij}
+
\mathbf{A}_{iS}\mathbf{D}_S^{-1}\mathbf{A}_{Sj}\\
&+
\mathbf{A}_{iS}\mathbf{D}_S^{-1}\mathbf{A}_{SS}
\mathbf{D}_S^{-1}\mathbf{A}_{Sj}
+\cdots,
\end{aligned}
\]
or, entrywise,
\[
R_{ij}^{-1}
=
A_{ij}
+
\sum_{k\in S}\frac{A_{ik}A_{kj}}{d_k}
+
\sum_{k,\ell\in S}
\frac{A_{ik}A_{k\ell}A_{\ell j}}{d_kd_\ell}
+\cdots,
\]
which is \Cref{eq:er-expansion}. The successive terms correspond to
one-hop, two-hop, three-hop, and longer multi-hop contributions. More
precisely, they sum weighted walks from $i$ to $j$ whose intermediate
vertices lie in $S$. Intermediate vertices may repeat at higher orders.

The derivation above assumes a connected graph. When the denoised graph used
in practice is disconnected, effective resistance is computed separately
within each connected component. Pairs in different components are assigned
zero inverse-ER coupling, equivalently $R_{ij}=\infty$, as described in
Appendix~\ref{app:impl}.

\FloatBarrier
\section{Implementation Details}
\label{app:impl}

\paragraph{Fixed as part of the method.} GRID always applies modularity
denoising to the attention graph, computes effective resistance on the
denoised graph, and forms the normalized inverse-ER coupling score
$q_{ij}=R_{ij}^{-1}/\bar d$. This normalization removes uniform graph-scale
drift as the masked graph shrinks, so the scheduled threshold $q_t^\star$
retains a consistent meaning across decoding steps. Positions are selected by
the greedy independent-set rule of Algorithm~\ref{alg:grid}. These components
are fixed as part of the method rather than tuned.

\paragraph{Restricting the graph to masked positions.}
GRID needs coupling scores only among the currently masked positions.
We therefore compute resistance on the graph induced by $M$ rather than
retaining prompt tokens and already-unmasked positions as intermediate
resistance vertices, which would substantially enlarge the graph even though
they cannot be selected. These positions still shape the attention weights
through the full model forward pass before this restriction. Thus, indirect
routes in the resistance computation run through masked positions only. This
restriction is a practical approximation that keeps the graph small.

\paragraph{Disconnected denoised graphs.}
The denoising in \Cref{eq:modularity} can set edge weights to zero and
disconnect $\widehat{\mathbf{A}}$. We therefore compute effective resistance
separately within each connected component. For positions in different
components, we define $q_{ij}=0$, equivalently treating
$R_{ij}=\infty$, since no positive-weight path connects them in the denoised
graph.

\paragraph{Generation settings.}
For the main end-to-end comparison in Table~\ref{tab:grid}, we use block length $32$ for all models.
The generation length is $256$ for
LLaDA-8B-Instruct, LLaDA-1.5, and Dream-v0-Instruct-7B, and $512$ for
LLaDA 2 Mini, following its standard decoding setup. For all LLaDA 2 Mini
runs, decoding stops once a fully generated answer ending in EOS is obtained,
rather than continuing to decode tokens that would subsequently be discarded.
Since evaluation already truncates the generated output at the first EOS, this
does not change the scored answer; it only avoids unnecessary computation
after generation is complete. Consequently, the reported number of decoding
steps for LLaDA 2 Mini can be smaller than the maximum generation length even
for top-1 decoding (e.g., $426.3$ steps on HumanEval in \Cref{tab:grid}).
This early stopping is applied consistently to all LLaDA 2 Mini methods
reported in \Cref{tab:grid} and is not used for the other models.

\paragraph{Evaluation protocol.}
All samplers, including Top-1, are evaluated using the same model-specific prompts, benchmark examples, and scoring procedures. We apply each model's chat template; for LLaDA-8B-Instruct, few-shot demonstrations are included in a single user message without a system prompt. We evaluate GSM8K (1,319 examples, 5-shot), full MATH (5,000 examples, 4-shot), HumanEval (164 examples, zero-shot), and MBPP (500 examples, 3-shot). GSM8K uses flexible numerical answer extraction, while MATH uses Hugging Face's Math-Verify evaluator for symbolic equivalence. For both math benchmarks, outputs are truncated at task-specific stop sequences before scoring. For HumanEval, we extract the first Python code block when present (otherwise use the full completion), prepend the original problem prompt, and apply DAWN's code sanitizer before executing the tests. For MBPP, we process the full completion without stop-word truncation, extract fenced code when present, and apply the same sanitizer before executing the setup code and test assertions. These procedures are applied uniformly to all samplers.

\paragraph{Shared GRID settings.}
The coupling-threshold schedule follows \cref{eq:grid-score}. The attention-sink
threshold $\tau_{\mathrm{sink}}$ is not tuned but taken from the DAWN
implementation: $0.01$ for the LLaDA models and $0.03$ for
Dream-v0-Instruct-7B. For LLaDA-8B-Instruct, LLaDA-1.5, and
Dream-v0-Instruct-7B, we use $\tau_{\mathrm{high}}=0.9$; for LLaDA 2 Mini,
$\tau_{\mathrm{high}}$ is included in the HumanEval grid search described
below.

\paragraph{Tuned GRID hyperparameters.}
Following DAWN, we select GRID's hyperparameters by grid search on HumanEval,
separately for each model, and reuse the selected configuration unchanged on
the other three benchmarks. Among the evaluated configurations, we select the fastest operating point
whose HumanEval accuracy is at least that of DAWN under the same model.
We use DAWN as the reference because it is the closest structural baseline
to GRID. For LLaDA-8B-Instruct, LLaDA-1.5, and
Dream-v0-Instruct-7B, we search the base coupling threshold
$q_0 \in \{0.01,0.03,0.05,0.07,0.09\}$, the confidence floor
$\tau_{\mathrm{low}} \in \{0.25,0.3,0.35,0.4,0.45,0.5\}$, and the schedule
rate $\delta \in \{0.01,0.03,0.05,0.07,0.09,0.11,0.15,0.2\}$.
The selected configurations $(q_0,\tau_{\mathrm{low}},\delta)$ are
$(0.01,0.25,0.15)$ for LLaDA-8B-Instruct,
$(0.07,0.5,0.03)$ for LLaDA-1.5, and
$(0.01,0.35,0.07)$ for Dream-v0-Instruct-7B.

For LLaDA 2 Mini, we search
$q_0 \in \{0.01,0.03,0.05,0.07,0.09\}$,
$\tau_{\mathrm{low}} \in \{0.3,0.4,0.5,0.6\}$,
$\delta \in \{0.05,0.1,0.15,0.2\}$, and
$\tau_{\mathrm{high}} \in \{0.9,0.93,0.95,0.97\}$.
The selected LLaDA 2 Mini configuration
$(q_0,\tau_{\mathrm{low}},\delta,\tau_{\mathrm{high}})$ is
$(0.03,0.6,0.1,0.97)$.
A one-at-a-time sensitivity analysis of the LLaDA-1.5 configuration is
provided in Appendix~\ref{app:param-sensitivity}.

\paragraph{Baselines.}
For KLASS, DAWN, and CLAD, we use the official implementations released
by the respective authors. For EB-Sampler and Fast-dLLM, we use the
implementations provided in the official DAWN codebase. Since no official
implementation of PUNT is publicly available, we implement it following the
method described in the paper.

For LLaDA-8B-Instruct, LLaDA-1.5, and Dream-v0-Instruct-7B, the baselines use
their published settings. Since the competing samplers do not report settings
for LLaDA 2 Mini, for this model we tune their applicable hyperparameters by
grid search on HumanEval and reuse each selected configuration unchanged on
MBPP, GSM8K, and MATH. Thus, both GRID and the tuned baselines use HumanEval
for model-specific hyperparameter selection.

For DAWN on LLaDA 2 Mini, we use
$\tau_{\mathrm{sink}}=0.01$ and select
$\tau_{\mathrm{edge}}=0.05$ from
$\{0.03,0.05,0.07,0.09,0.11\}$,
$\tau_{\mathrm{induce}}=0.85$ from
$\{0.7,0.75,0.8,0.85,0.9\}$,
$\tau_{\mathrm{low}}=0.9$ from
$\{0.75,0.8,0.85,0.9,0.95\}$, and
$\tau_{\mathrm{high}}=0.95$ from
$\{0.9,0.93,0.95,0.97\}$.
For EB-Sampler, we use \texttt{factor}$=0.3$, selected from
$\{1,0.7,0.5,0.3,0.1\}$.
For Fast-dLLM, we use \texttt{threshold}$=0.95$, selected from
$\{0.7,0.75,0.8,0.85,0.9,0.95\}$.
For CLAD, we use \texttt{threshold}$=0.9$, selected from
$\{0.7,0.75,0.8,0.85,0.9,0.95\}$.
For KLASS and PUNT, we use the same default settings as for the other LLaDA
models.

The threshold-sweep experiments are separate controlled experiments that run
the compared methods outside their published operating points
(Appendix~\ref{app:controlled}) and degree-normalize the dependency scores before
thresholding (Appendix~\ref{app:degnorm}).

\paragraph{Hardware.}
All experiments use NVIDIA A10G GPUs with $24$\,GB of memory per GPU.
LLaDA-8B-Instruct, LLaDA-1.5, and Dream-v0-Instruct-7B are run on a single
GPU, while LLaDA 2 Mini is loaded across two GPUs to accommodate the larger
model. All methods compared within a given model use the same hardware
configuration. Tokens-per-second figures are therefore directly comparable
across samplers for the same model, but not directly across models using
different hardware configurations or to measurements on other accelerators.
The threshold sweeps, controlled analyses, and per-step cost measurements of
\Cref{fig:cost} use LLaDA-8B-Instruct on a single GPU running without
contention.

\section{ParallelBench Evaluation}
\label{app:parallelbench}

ParallelBench~\citep{kang2026parallelbench} contains $17$ tasks grouped into
three categories: Waiting Line, Text Writing, and Puzzles. We merge the tasks within each category for category-level evaluation and
evaluate LLaDA-8B-Instruct on all three categories. Each task retains its
benchmark-specific score, and the category-level score and average decoding
steps are computed by averaging over the constituent tasks as defined below. Waiting Line uses generation and block
length $32$, while Text Writing and Puzzles use generation and block length
$64$. Top-1 decoding, which decodes one position per step, provides the
reference score for each task.

\paragraph{Parameter sweeps.}
For each parallel sampler, we evaluate every parameter setting on every task
and aggregate the results within each category. Operating-point selection is
performed only after this aggregation, so the same parameter setting is used
across all tasks in a category. For GRID, we fix
$\delta=0.15$ to the value selected for LLaDA-8B-Instruct on HumanEval and
sweep
\[
q_0\in\{0.01,0.03,0.05,0.07,0.10,0.15,0.20\},
\]
\[
\tau_{\mathrm{low}}\in
\{0.25,0.30,0.40,0.50,0.60,0.70,0.80,0.85,0.90\}.
\]

For DAWN, we sweep
\[
\tau_{\mathrm{edge}}\in
\{0.01,0.05,0.10,0.15,0.20,0.30,0.40\},
\]
\[
\tau_{\mathrm{low}}\in
\{0.30,0.40,0.50,0.60,0.70,0.80,0.85,0.90\}.
\]

For Fast-dLLM, we sweep
\[
\texttt{threshold}\in
\{0.50,0.55,0.60,0.65,0.70,0.75,0.80,0.85,0.90,0.95,0.99\}.
\]
For EB-Sampler, we sweep
\[
\texttt{factor}\in
\{0.50,0.55,0.60,0.65,0.70,0.75,0.80,0.85,0.90,0.95,1.00,
1.20,1.50,2.00\}.
\]
For KLASS, we fix the confidence threshold to $0.6$ and history length to $2$
and sweep
\[
\texttt{kl\_threshold}\in
\{0.01,0.05,0.10,0.20,0.30,0.50,0.70,0.90,1.20,1.50,2.00,
3.00,5.00,10.00\}.
\]
For CLAD, we use max symmetrization and sweep
\[
\texttt{clad\_threshold}\in
\{0.30,0.40,0.50,0.55,0.60,0.65,0.70,0.75,0.80,0.85,0.90,
0.95,0.97\}.
\]
PUNT is omitted because it performs additional model evaluations within a
nominal decoding step, making nominal step counts non-comparable.

\paragraph{Category-level matched-quality metric.}
Let $\mathcal C$ denote a ParallelBench category,
$\theta\in\Theta_m$ an evaluated parameter setting of method $m$, and
$t\in\mathcal C$ a constituent task. The same setting $\theta$ is used across
all tasks in $\mathcal C$. We define the category-level score and average
decoding steps as
\[
Q(m,\mathcal C;\theta)
=
\frac{1}{|\mathcal C|}
\sum_{t\in\mathcal C} Q(m,t;\theta),
\qquad
S(m,\mathcal C;\theta)
=
\frac{1}{|\mathcal C|}
\sum_{t\in\mathcal C}
\operatorname{Steps}(m,t;\theta),
\]
where $Q(m,t;\theta)$ is the benchmark-specific score on task $t$. Each
constituent task therefore contributes equally to the category-level
evaluation. The corresponding category-level top-1 reference score is
\[
Q_{\mathrm{top1}}(\mathcal C)
=
\frac{1}{|\mathcal C|}
\sum_{t\in\mathcal C}Q_{\mathrm{top1}}(t).
\]

For quality target $\alpha\in\{0.90,0.95,0.99\}$, every sampler is required
to satisfy the same category-level quality constraint. Its matched-quality
step count is
\[
S_\alpha(m,\mathcal C)
=
\min_{\theta\in\Theta_m}
\left\{
S(m,\mathcal C;\theta):
Q(m,\mathcal C;\theta)
\ge
\alpha Q_{\mathrm{top1}}(\mathcal C)
\right\}.
\]
If no evaluated setting reaches the target, we set
$S_\alpha(m,\mathcal C)=+\infty$.

Let
\[
\mathcal B=
\{\text{Fast-dLLM, EB-Sampler, KLASS, DAWN, CLAD}\}.
\]
The fastest competing sampler is selected once for each category and quality
target:
\[
S_\alpha^{\mathrm{base}}(\mathcal C)
=
\min_{m\in\mathcal B}S_\alpha(m,\mathcal C).
\]
We report GRID's matched-quality decoding-step speedup as
\[
r_{\alpha,\mathcal C}
=
\frac{
S_\alpha^{\mathrm{base}}(\mathcal C)
}{
S_\alpha(\mathrm{GRID},\mathcal C)
}.
\]
Thus, $r_{\alpha,\mathcal C}>1$ means that GRID requires fewer decoding
steps than the fastest competing sampler, $r_{\alpha,\mathcal C}=1$
denotes parity, and $r_{\alpha,\mathcal C}<1$ means that the competing
sampler requires fewer steps.

\begin{figure}[p]
    \centering
    \begin{subfigure}[t]{0.48\textwidth}
        \centering
        \includegraphics[width=\linewidth]{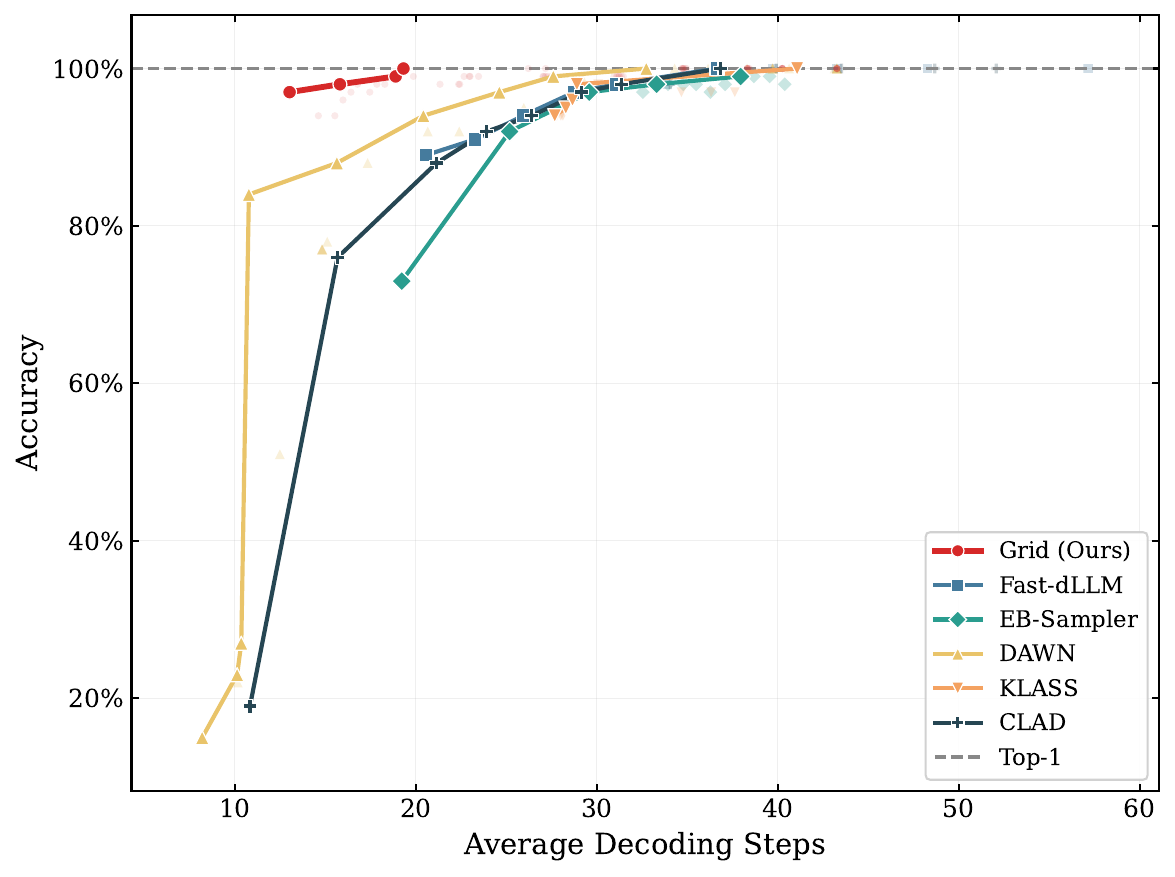}
        \caption{Words-to-Sentence Hard (Text Writing)}
    \end{subfigure}
    \hfill
    \begin{subfigure}[t]{0.48\textwidth}
        \centering
        \includegraphics[width=\linewidth]{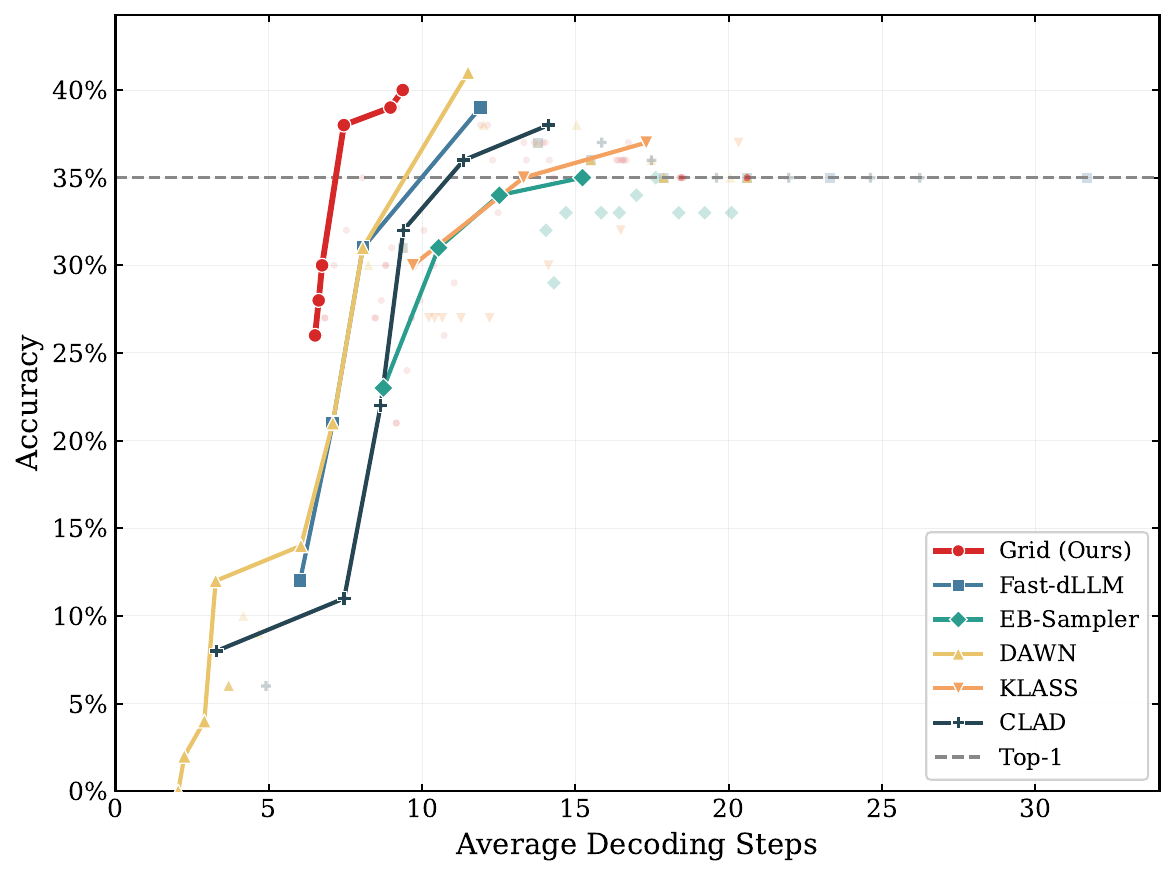}
        \caption{Sudoku (Puzzles)}
    \end{subfigure}

    \vspace{0.8em}

    \begin{subfigure}[t]{0.48\textwidth}
        \centering
        \includegraphics[width=\linewidth]{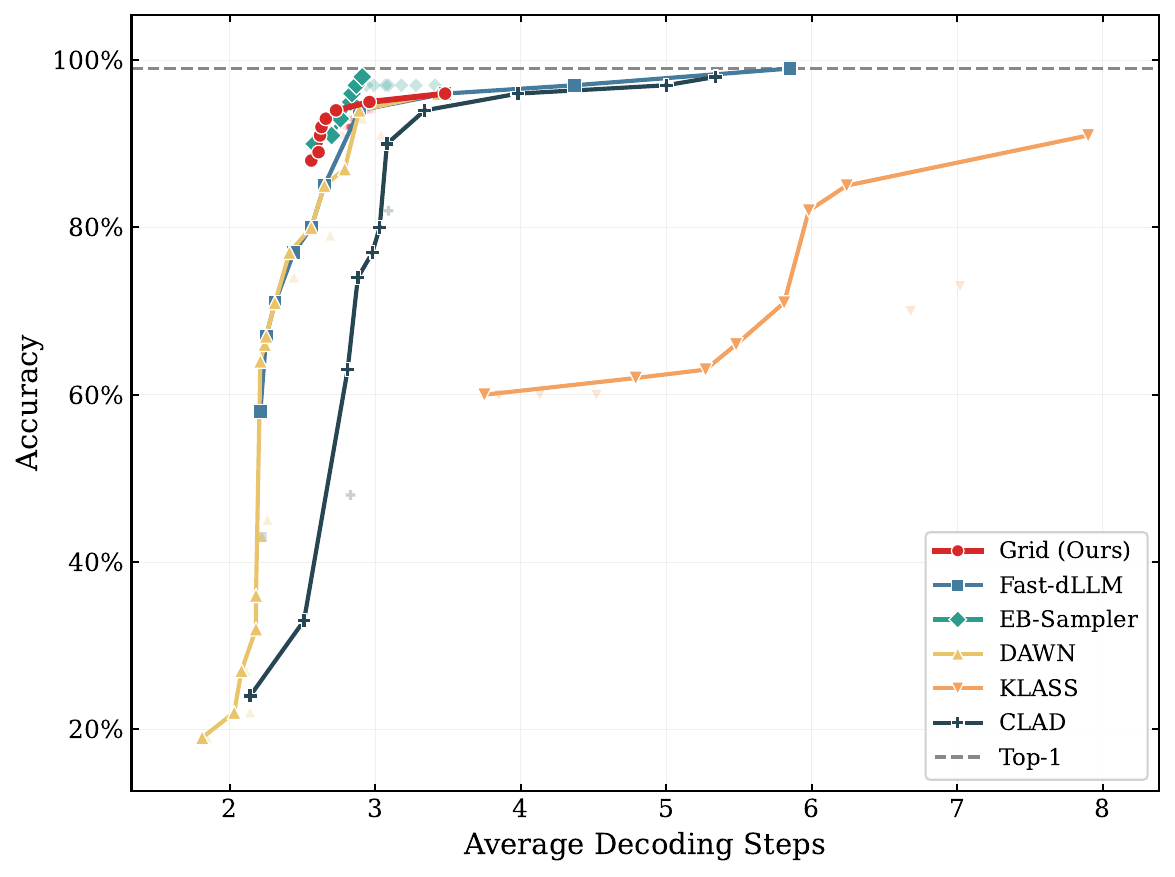}
        \caption{Reverse (Waiting Line)}
    \end{subfigure}

    \caption{\textbf{Representative ParallelBench score--steps trade-offs.}
    Faint markers show all evaluated operating points from the parameter
    sweeps, while solid curves show the corresponding Pareto frontiers. The
    dashed line denotes the top-1 task score. We show Sudoku as a
    representative Puzzles task, Words-to-Sentence Hard as a representative
    Text Writing task, and Reverse as a representative Waiting Line task.}
    \label{fig:parallelbench-pareto}
\end{figure}

\paragraph{Representative score--steps frontiers.}
\Cref{fig:parallelbench-pareto} shows one representative task from each
ParallelBench category: Sudoku from Puzzles, Words-to-Sentence Hard from Text
Writing, and Reverse from Waiting Line. These per-task plots provide
qualitative views of the score--steps trade-off, while the summary results in
\Cref{tab:pb-summary} use the category-level evaluation defined above. The
plots show both the complete set of evaluated operating points and the
corresponding Pareto frontiers.

\paragraph{Robustness.}
To evaluate sensitivity to GRID's schedule parameter, we fix $\delta$ in turn
to each tested value
\[
\delta\in
\{0.01,0.03,0.05,0.07,0.09,0.11,0.15,0.20,0.25,0.30,0.35,0.40\}
\]
and recompute the category-level matched-quality metric while sweeping
$(q_0,\tau_{\mathrm{low}})$ as above. At the $90\%$ quality target, GRID's
decoding-step speedup over the fastest competing sampler ranges from
$\times1.01$--$\times1.05$ on Waiting Line,
$\times1.39$--$\times1.76$ on Text Writing, and
$\times1.30$--$\times1.65$ on Puzzles. At the $95\%$ target, the
corresponding ranges are $\times1.06$--$\times1.08$,
$\times1.79$--$\times2.10$, and $\times1.30$--$\times1.64$,
respectively, across the evaluated values of $\delta$.

\FloatBarrier

\section{Additional DAPD and PUNT Evaluations}
\label{app:dapd}

\subsection{DAPD at Block Size 256}
We additionally evaluate DAPD~\citep{kim2026dapd} using its official implementation on LLaDA-8B-Instruct under our benchmark evaluation framework.
The results already reported in the original manuscript use a single block of length $256$, matching DAPD's original setup, with generation length $256$. We also tested block size $32$ and observed similarly reduced accuracy.

We swept the dependency-threshold schedule over $\tau_{\min}\in\{0.005,0.01,0.02,0.03\}$ and $\tau_{\max}\in\{0.02,0.03,0.04,0.05,0.10,0.15\}$. We prioritized accuracy when selecting operating points with decoding steps roughly comparable to DAWN. The selected thresholds are $\tau_{\min}=0.01$ for all benchmarks, with $\tau_{\max}=0.15$ for HumanEval and MBPP and $\tau_{\max}=0.05$ for GSM8K and MATH.
Table~\ref{tab:dapd} reports the resulting operating points.

\begin{table}[t]
\centering
\caption{DAPD results on LLaDA-8B-Instruct under our benchmark evaluation.
Block size and generation length are both $256$.}
\label{tab:dapd}
\small
\begin{tabular}{lrrr}
\toprule
Benchmark & Acc. $\uparrow$ & Steps $\downarrow$ & TPS $\uparrow$ \\
\midrule
HumanEval & 31.1 & 53.5 & 27.86 \\
MBPP      & 38.9 & 70.7 & 6.08  \\
GSM8K     & 52.5 & 55.9 & 8.82  \\
MATH      & 23.2 & 64.1 & 10.80 \\
\bottomrule
\end{tabular}
\end{table}

DAPD ranks masked positions using a score that combines prediction confidence with the node's degree in the attention graph, and greedily selects nonconflicting positions. In our evaluation, we observed that positions with relatively low prediction confidence can nevertheless receive high ranking scores when their attention-graph degree is high, causing them to be prioritized for decoding. We believe that committing such low-confidence positions contributes to the observed accuracy degradation despite the reduced decoding-step count. We therefore report DAPD separately from the main E2E comparison.

\subsection{PUNT at Block Size 256}

We additionally evaluate PUNT~\citep{azangulov2026parallel} on LLaDA-8B-Instruct using a single block of length $256$ and generation length $256$, under the same benchmark evaluation protocol as our main comparison. We sweep $\epsilon\in\{0.01,0.02,0.03,0.04\}$, which controls the tolerance of PUNT's dependency tests and its speed--accuracy trade-off. Table~\ref{tab:punt-block256} reports the results alongside the original block-$32$ results from Table~\ref{tab:grid} for reference.

\begin{table}[t]
\centering
\caption{\textbf{PUNT block-size evaluation on LLaDA-8B-Instruct.} Each entry reports accuracy (\%) / average decoding steps / TPS. The block-$32$ row reproduces the original Table~\ref{tab:grid} results for reference. All runs use generation length $256$.}
\label{tab:punt-block256}
\scriptsize
\setlength{\tabcolsep}{3pt}
\renewcommand{\arraystretch}{1.15}
\resizebox{\linewidth}{!}{%
\begin{tabular}{@{}llcccc@{}}
\toprule
Block & $\epsilon$
& \shortstack{HumanEval\\Acc. / Steps / TPS}
& \shortstack{MBPP\\Acc. / Steps / TPS}
& \shortstack{GSM8K\\Acc. / Steps / TPS}
& \shortstack{MATH\\Acc. / Steps / TPS} \\
\midrule
$32$ & --
& 39.6 / 53.6 / 5.55
& 39.8 / 44.1 / 2.11
& 75.9 / 54.9 / 1.94
& 33.3 / 64.5 / 2.29 \\
\midrule
$256$ & $0.01$
& 42.1 / 80.4 / 2.56
& 41.0 / 63.8 / 0.89
& 59.4 / 70.9 / 0.96
& 24.2 / 78.3 / 1.22 \\
$256$ & $0.02$
& 40.2 / 61.5 / 3.38
& 40.2 / 44.8 / 1.23
& 56.0 / 52.6 / 1.31
& 23.7 / 58.5 / 1.64 \\
$256$ & $0.03$
& 39.0 / 50.0 / 4.16
& 38.2 / 37.3 / 1.50
& 54.0 / 43.5 / 1.59
& 24.0 / 48.1 / 2.01 \\
$256$ & $0.04$
& 37.2 / 43.6 / 4.78
& 37.2 / 31.9 / 1.70
& 55.9 / 37.3 / 1.86
& 24.5 / 41.1 / 2.36 \\
\bottomrule
\end{tabular}%
}
\end{table}

At block size $32$, PUNT achieves broadly comparable accuracy to the other samplers in Table~\ref{tab:grid}. At block size $256$, conservative settings retain similar accuracy on HumanEval and MBPP, while accuracy decreases substantially on GSM8K and MATH. At similar decoding-step counts, throughput is generally lower with larger blocks, consistent with PUNT's additional dependency-testing cost of approximately $\lceil\log_2 |M|\rceil$ model evaluations per step.

PUNT's original paper uses generation length $512$ for HumanEval, MBPP, and GSM8K, under a different evaluation setup. We retain generation length $256$ for consistency across methods. The results therefore characterize PUNT's larger-block behavior under our evaluation protocol rather than reproducing its original experimental setting.

\section{Degree Normalization of Dependency Scores}
\label{app:degnorm}

Attention is computed over the full sequence, whereas the dependency graph
used by GRID contains only the currently masked positions. As positions are
committed, this induced graph changes in size and the overall magnitude of its
retained edge weights can change. A fixed threshold on raw inverse ER could
therefore drift in meaning because of global graph scale rather than relative
connectivity.

We remove this multiplicative scale dependence using the mean weighted degree
$\bar d=\vol(\widehat{\mathbf{A}})/|M|$ of the current denoised graph.
Consider a uniform rescaling $\mathbf{A}\mapsto s\mathbf{A}$ with $s>0$.
Then $d_i\mapsto sd_i$ and
$\vol(\mathbf{A})\mapsto s\vol(\mathbf{A})$, so
\Cref{eq:modularity} gives
$\widehat{\mathbf{A}}\mapsto s\widehat{\mathbf{A}}$.
Effective resistance consequently scales as
$R_{ij}\mapsto R_{ij}/s$, while
$\bar d\mapsto s\bar d$. Hence
$q_{ij}=R_{ij}^{-1}/\bar d$ is invariant to uniform edge-weight rescaling.

Within a decoding step, $\bar d$ is common to all pairs, so the normalization preserves their ordering. It removes only the global multiplicative scale; changes in relative edge weights or graph structure remain reflected in $q_{ij}$. For the attention-edge score, the corresponding scale-invariant quantity is $A_{ij}/\bar d$.

For GRID, the normalization is part of the method
(Section~\ref{sec:grid}). For the attention-edge score, we apply the analogous normalization only in controlled experiments that sweep a dependency threshold to trace a frontier (\Cref{fig:bench,fig:pareto_lmeval,fig:ablation_depbench,fig:ablation_lmeval}). This isolates the quality of the dependency score from changes in graph scale. The E2E comparison in Table~\ref{tab:grid} uses DAWN exactly as published, without this additional normalization.

\section{Controlled DAWN--GRID Comparisons}
\label{app:controlled}

This appendix details the controlled DAWN--GRID comparisons used in \Cref{sec:benchmark} and on the four standard code and math benchmarks. Both comparisons use a shared selection procedure to isolate the dependency-scoring mechanism.

\paragraph{Shared simplified protocol.}
We use simplified DAWN and GRID variants with the same confidence-ordered
greedy selection procedure while retaining their respective dependency
scores. We disable the immediate-commit stage by setting
$\tau_{\mathrm{high}}=1.1$, remove the confidence floor with
$\tau_{\mathrm{low}}=0$, and disable DAWN's anchor-guided stage with
$\tau_{\mathrm{induce}}=1.1$. Both variants use
$\tau_{\mathrm{sink}}=0.01$. GRID retains its inverse-ER dependency score,
while DAWN retains its direct attention-edge score. Both scores are
degree-normalized before thresholding, as detailed in
Appendix~\ref{app:degnorm}. These simplified variants are used only for
controlled analysis.

\paragraph{Dep-Bench.}
On Dep-Bench, each variant sweeps its dependency-score threshold to trace the
slot-accuracy--decoding-steps frontier in
\Cref{fig:bench}\emph{(a)}. For \Cref{fig:bench}\emph{(b)}, we compare
operating points at approximately $9$ average decoding steps.
\Cref{fig:bench}\emph{(c)} evaluates each threshold setting relative to the
known task-dependency graph.

\begin{figure}[t]
    \centering
    \includegraphics[width=\textwidth]{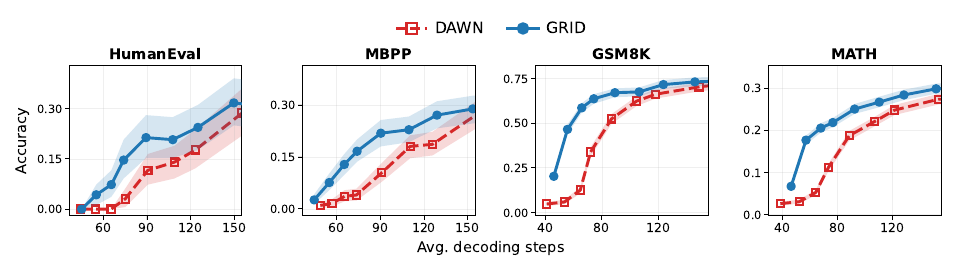}
    \caption{\textbf{Controlled comparison of simplified DAWN and GRID
    variants on standard code and math benchmarks.}
    Accuracy vs.\ average decoding steps with LLaDA-8B-Instruct. Both variants
    use the same confidence-ordered greedy selection procedure while retaining
    their respective dependency scores. Shaded bands are $95\%$ bootstrap
    confidence intervals.}
    \label{fig:pareto_lmeval}
\end{figure}

\paragraph{Standard code and math benchmarks.}
We repeat the same controlled comparison with LLaDA-8B-Instruct on HumanEval,
MBPP, GSM8K, and MATH, using task accuracy in place of slot accuracy (\Cref{fig:pareto_lmeval}). All runs
use generation length $256$ and block length $32$. GRID sweeps its inverse-ER
threshold over $[0.06,0.46]$, while DAWN sweeps its direct-edge threshold
$\tau_{\mathrm{edge}}$ over $[0.0057,0.162]$. The ten threshold values are
paired one-to-one and calibrated on HumanEval to matched average step counts
spanning approximately $45$ to $200$ steps. The remaining benchmarks land
near, but not exactly on, these targets.

Across all four benchmarks, GRID is at least as accurate as DAWN over the
evaluated decoding budgets, with the advantage increasing at tighter budgets.
On GSM8K at around $65$ average steps, for example, GRID reaches $0.59$
accuracy versus $0.12$ for DAWN.

\section{Ablations}
\label{app:ablation}

\subsection{Denoising Without Effective Resistance}

To isolate whether modularity denoising alone accounts for the improvement, we
add a third curve---\emph{modularity-normed attention}---which uses
$\widehat A_{ij}$ (\Cref{eq:modularity}) directly as the coupling score,
bypassing effective resistance. We evaluate it under the same controlled
protocol as the direct-edge attention and inverse-ER variants on both
Dep-Bench (\Cref{sec:benchmark}) and the four standard code and math
benchmarks (Appendix~\ref{app:controlled}). All other settings are identical
within each comparison.

\begin{figure}[htbp]
    \centering
    \includegraphics[width=\textwidth]{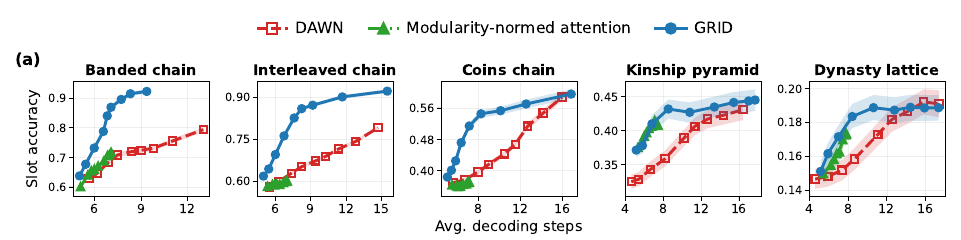}
    \caption{Ablation on Dep-Bench
    (\Cref{sec:benchmark}, LLaDA-8B-Instruct, $1500$ examples per dataset).
    Slot accuracy vs.\ average decoding steps (up-left is better). The
    modularity-normed variant is confined to ${\approx}5$--$7$ steps.
    Shaded bands are $95\%$ bootstrap confidence intervals.}
    \label{fig:ablation_depbench}
\end{figure}

\begin{figure}[htbp]
    \centering
    \includegraphics[width=\textwidth]{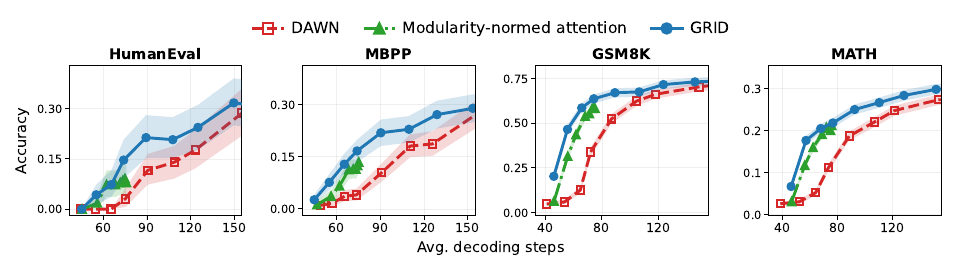}
    \caption{Ablation on the four standard code and math benchmarks
    (LLaDA-8B-Instruct, controlled protocol of
    Appendix~\ref{app:controlled}). The same three coupling measures are compared,
    and the modularity-normed variant is confined to ${\approx}50$--$80$ steps.
    Shaded bands are $95\%$ bootstrap confidence intervals.}
    \label{fig:ablation_lmeval}
\end{figure}

In both settings
(Figures~\ref{fig:ablation_depbench} and~\ref{fig:ablation_lmeval}), the
modularity-normed variant is confined to a narrow range of decoding steps
(${\approx}5$--$7$ on Dep-Bench and ${\approx}50$--$80$ on the
standard code and math benchmarks) across the threshold sweep. Subtracting the degree-driven
null sets many pairwise coupling scores to zero, leaving a sparse conflict
graph. These zero-score pairs remain nonconflicting across the sweep, so the
greedy independent set admits many positions per step and the variant remains
in a low-step regime. Empirically, varying the threshold changes the selected-set
size only modestly, resulting in the narrow range of decoding steps. Effective resistance dominates both
alternatives across the evaluated step budgets, showing that the improvement
comes from the ER connectivity measure rather than modularity denoising alone.

\subsection{Alternative Multi-Hop Scores}
\label{app:multihop-scores}

Here we test whether the benefit of modeling multi-hop connectivity extends
beyond effective resistance. Under the same controlled Dep-Bench protocol
described in Appendix~\ref{app:controlled}, we compare inverse ER with two
standard alternative multi-hop graph measures, Katz
similarity~\citep{katz1953new} and the heat
kernel~\citep{kondor2002diffusion}. The ER, Katz, and heat-kernel variants use
the same modularity-denoised attention graph, confidence-ordered greedy
selection, and disabled confidence gates, so they differ only in the pairwise
multi-hop coupling score. We additionally include direct-edge attention as the
one-hop reference.

Let $\widehat{\mathbf A}$ be the modularity-denoised adjacency and define
$\widetilde{\mathbf A}=\widehat{\mathbf A}/\bar d$, where $\bar d$ is its mean
weighted degree. For Katz similarity, let
$\rho=\lambda_{\max}(\widetilde{\mathbf A})$ and define
\[
    \mathbf K_\gamma
    =
    \left(
        \mathbf I-\frac{\gamma}{\rho}\widetilde{\mathbf A}
    \right)^{-1}
    -\mathbf I
    =
    \sum_{m\geq1}
    \left(\frac{\gamma}{\rho}\right)^m
    \widetilde{\mathbf A}^{\,m}.
\]
The spectral-radius normalization makes $\gamma\in(0,1)$ a scale-independent
range parameter and guarantees convergence. We evaluate
$\gamma\in\{0.3,0.6,0.9\}$.

For the heat kernel, let
\[
    \widetilde{\mathcal L}
    =
    \widetilde{\mathbf D}-\widetilde{\mathbf A}
\]
be the graph Laplacian of $\widetilde{\mathbf A}$ and define
\[
    \mathbf H_t=\exp(-t\widetilde{\mathcal L}).
\]
The diffusion time $t$ controls the effective range of the score, and we
evaluate $t\in\{1,2,4\}$. In both cases, larger off-diagonal scores indicate
stronger coupling. For every value of $\gamma$ or $t$, we independently sweep
the coupling threshold to trace the slot-accuracy--decoding-steps frontier.
Because the score scale changes with the range parameter, each value uses a
six-point threshold grid chosen to span the relevant decoding-step range, and
each operating point is plotted at its measured average number of steps.

\begin{figure}[p]
    \centering
    \includegraphics[width=0.95\textwidth]{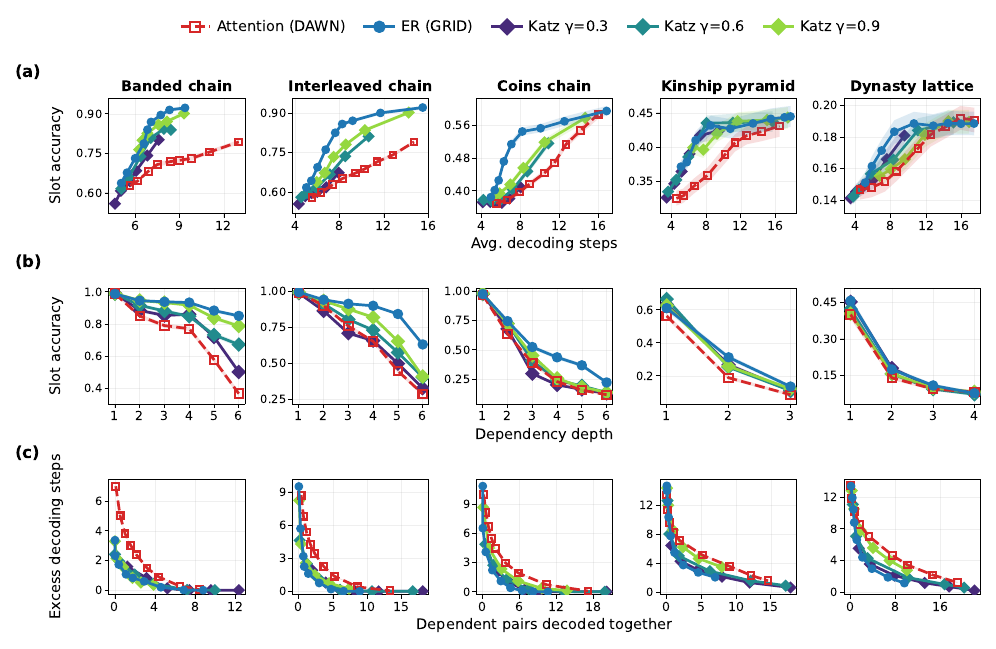}
    \caption{Katz multi-hop score ablation on Dep-Bench
    (LLaDA-8B-Instruct). Each Katz curve fixes
    $\gamma\in\{0.3,0.6,0.9\}$ and sweeps its coupling threshold.
    \emph{(a)} Slot accuracy vs.\ average decoding steps.
    \emph{(b)} Accuracy by dependency depth, using for each
    score and dataset the swept operating point closest to $9$ average
    decoding steps.
    \emph{(c)} Excess decoding steps vs.\ dependent pairs decoded together.
    Attention and ER are the same reference variants as in
    \Cref{fig:bench}.}
    \label{fig:katz-ablation}
\end{figure}

\begin{figure}[p]
    \centering
    \includegraphics[width=0.95\textwidth]{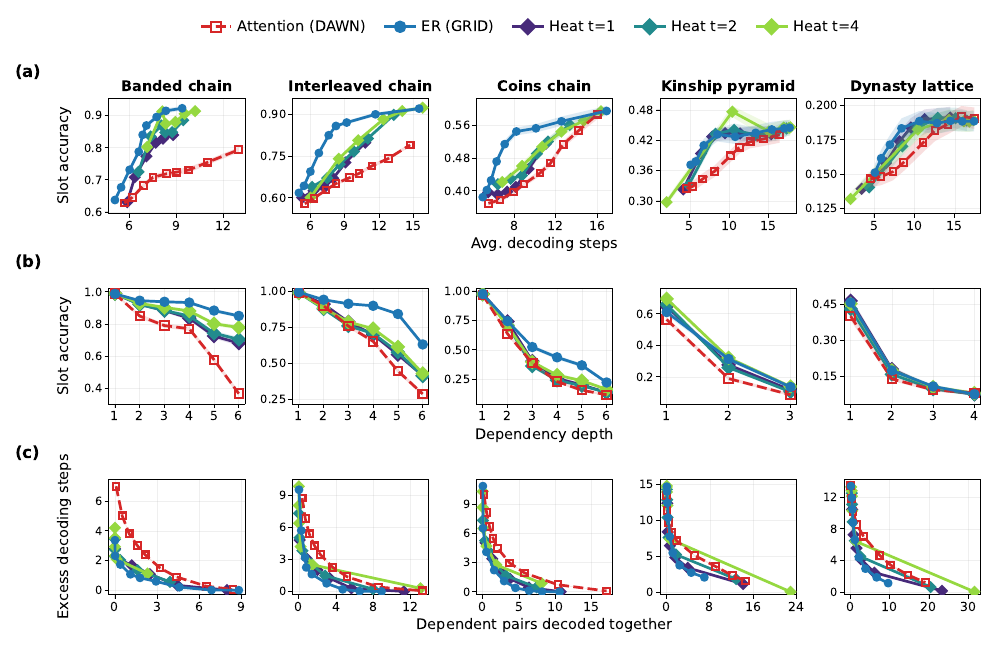}
    \caption{Heat-kernel multi-hop score ablation on Dep-Bench
    (LLaDA-8B-Instruct). Each heat-kernel curve fixes
    $t\in\{1,2,4\}$ and sweeps its coupling threshold.
    Panels and reference variants follow
    \Cref{fig:katz-ablation}.}
    \label{fig:heat-ablation}
\end{figure}

Figures~\ref{fig:katz-ablation} and~\ref{fig:heat-ablation} show that the
multi-hop benefit is not specific to effective resistance. On the chain
benchmarks, suitable Katz and heat-kernel settings can recover substantial
gains over direct-edge attention and preserve accuracy better as dependency
depth increases. Performance varies with $\gamma$ and $t$, and the relative
ordering also varies across dependency structures. Thus, alternative
multi-hop measures can also provide useful dependency scores. ER provides a
competitive choice without requiring an additional decay or diffusion-time
parameter to determine the multi-hop range.

\FloatBarrier

\subsection{Hyperparameter Sensitivity}
\label{app:param-sensitivity}

\begin{figure}[htbp]
    \centering
    \includegraphics[width=\textwidth]{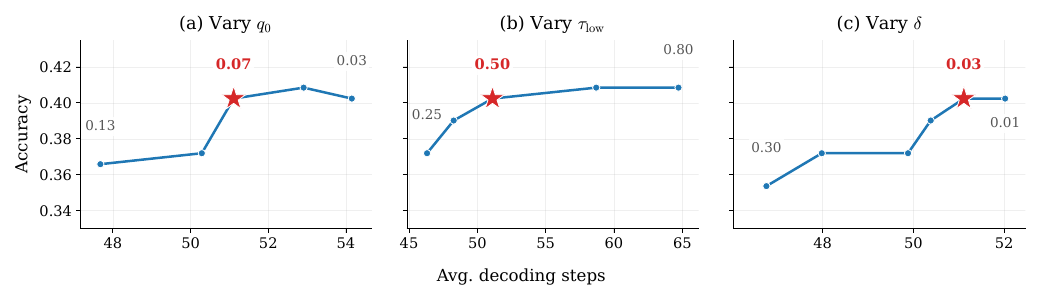}
    \caption{\textbf{One-at-a-time hyperparameter sensitivity.}
    LLaDA-1.5 on HumanEval. Each panel varies one of $q_0$,
    $\tau_{\mathrm{low}}$, or $\delta$ while fixing the other two at the
    reported configuration $(0.07,0.50,0.03)$. Points show accuracy against
    average decoding steps (up-left is better). The red star marks the
    reported configuration; labels indicate its parameter value and the
    endpoints of the displayed range.}
    \label{fig:param-sensitivity}
\end{figure}

We evaluate one-at-a-time sensitivity of GRID's three tuned hyperparameters on
HumanEval with LLaDA-1.5. Starting from the reported configuration
$(q_0,\tau_{\mathrm{low}},\delta)=(0.07,0.50,0.03)$, we vary one parameter
while fixing the other two. \Cref{fig:param-sensitivity} reports settings
spanning $q_0\in[0.03,0.13]$,
$\tau_{\mathrm{low}}\in[0.25,0.80]$, and
$\delta\in[0.01,0.30]$. These diagnostic ranges extend beyond the original
tuning grid and are not used to change the reported configuration.

Increasing $q_0$ or $\delta$ makes the coupling criterion more permissive and
generally reduces the number of decoding steps, while lowering
$\tau_{\mathrm{low}}$ admits more candidates for parallel decoding. More
aggressive settings eventually trade accuracy for fewer steps, while several
nearby settings achieve similar accuracy to the reported configuration.

\FloatBarrier

\subsection{Threshold-Schedule Ablation}
\label{app:no-schedule}

To assess the contribution of the step-dependent coupling threshold, we additionally evaluate GRID with $\delta=0$, fixing the threshold at $q_t^\star=q_0$ throughout decoding. We independently calibrate the remaining hyperparameters on HumanEval using LLaDA-8B-Instruct, following the same selection criterion as our main experiments. The selected configuration is $(q_0,\tau_{\mathrm{low}},\delta)=(0.05,0.30,0)$, which we apply unchanged to MBPP, GSM8K, and MATH. All other GRID components and evaluation settings remain unchanged.

\begin{table}[htbp]
\centering
\caption{\textbf{GRID without the threshold schedule.} Accuracy (\%) / average decoding steps / TPS on LLaDA-8B-Instruct. The configuration is calibrated on HumanEval and transferred unchanged to the remaining benchmarks.}
\label{tab:no-schedule}
\scriptsize
\setlength{\tabcolsep}{3pt}
\renewcommand{\arraystretch}{1.15}
\begin{tabular}{@{}lcccc@{}}
\toprule
Method & HumanEval & MBPP & GSM8K & MATH \\
\midrule
GRID ($\delta=0$)
& 36.6 / 52.8 / 27.80
& 42.8 / 46.6 / 10.90
& 78.4 / 51.0 / 10.00
& 33.2 / 65.9 / 10.80 \\
\bottomrule
\end{tabular}
\end{table}

Compared with the standard GRID configuration in \Cref{tab:grid}, disabling the schedule increases decoding steps and reduces throughput across all four benchmarks, while maintaining comparable accuracy. Nevertheless, GRID without the schedule remains faster than the fastest competing sampler at its original operating point in \Cref{tab:grid} on every benchmark. Thus, the step-dependent threshold improves efficiency but is not necessary for GRID's observed throughput advantage over these baselines.

\FloatBarrier

\subsection{Cross-Dataset Hyperparameter Transfer}
\label{app:cross-dataset-transfer}

To assess whether GRID's performance on HumanEval depends on calibration on that benchmark, we independently calibrate GRID on MBPP and GSM8K using LLaDA-8B-Instruct. For each calibration dataset, we select the configuration with the fewest decoding steps among those achieving at least DAWN's accuracy, following the selection criterion used in our main experiments (Appendix~\ref{app:impl}). We then evaluate each selected configuration unchanged across all four benchmarks. \Cref{tab:cross-dataset-transfer} compares these results with the original HumanEval-calibrated configuration and DAWN.

\begin{table}[htbp]
\centering
\caption{\textbf{Cross-dataset hyperparameter transfer on LLaDA-8B-Instruct.}
Each entry reports accuracy (\%) / average decoding steps, with TPS additionally reported for MATH. GRID configurations are calibrated on the indicated dataset and transferred unchanged to the remaining benchmarks. DAWN and HumanEval-calibrated GRID use the original configurations from \Cref{tab:grid}.}
\label{tab:cross-dataset-transfer}
\scriptsize
\setlength{\tabcolsep}{2pt}
\renewcommand{\arraystretch}{1.15}
\resizebox{\textwidth}{!}{%
\begin{tabular}{@{}llcccc@{}}
\toprule
Method / Calibration Dataset
& \shortstack{GRID hyperparameters\\$(q_0,\tau_{\mathrm{low}},\delta)$}
& \shortstack{HumanEval\\Acc. / Steps}
& \shortstack{MBPP\\Acc. / Steps}
& \shortstack{GSM8K\\Acc. / Steps}
& \shortstack{MATH\\Acc. / Steps / TPS} \\
\midrule
DAWN
& -- & 36.6 / 58.8 & 41.3 / 53.7 & 77.6 / 55.5 & 32.3 / 72.6 / 9.93 \\
GRID / HumanEval
& $(0.01,0.25,0.15)$ & 37.8 / 49.9 & 42.4 / 43.4 & 78.1 / 47.9 & 32.1 / 62.3 / 11.46 \\
GRID / MBPP
& $(0.01,0.25,0.15)$ & 37.8 / 49.9 & 42.4 / 43.4 & 78.1 / 47.9 & 32.1 / 62.3 / 11.46 \\
GRID / GSM8K
& $(0.01,0.30,0.20)$ & 36.5 / 47.3 & 40.1 / 40.4 & 77.8 / 46.2 & 31.7 / 60.4 / 11.80 \\
\bottomrule
\end{tabular}%
}
\end{table}

Calibrating on MBPP recovers the original HumanEval configuration. The GSM8K-calibrated configuration also transfers well to HumanEval, achieving nearly identical accuracy to DAWN (36.5\% vs.\ 36.6\%) with fewer decoding steps (47.3 vs.\ 58.8). On MATH, both configurations achieve comparable accuracy to DAWN with fewer steps and higher throughput. Although the accuracy--speed trade-off varies across calibration datasets, these results support GRID's ability to generalize to HumanEval without tuning on it.

\FloatBarrier

\section{Computational Cost}
\label{app:cost}

\begin{figure}[t]
    \centering
    \includegraphics[width=0.65\textwidth]{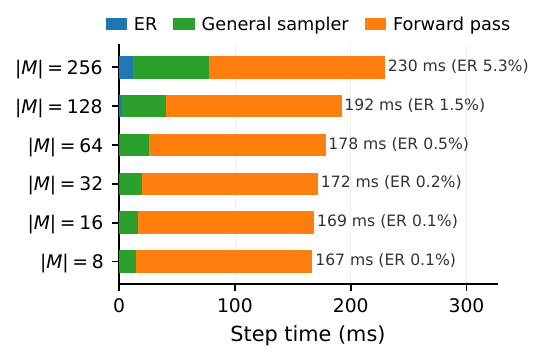}
    \caption{\textbf{Decoding-step runtime breakdown.}
    Mean step time on HumanEval with LLaDA-8B-Instruct,
    decomposed into model forward pass, general sampler
    operations, and effective-resistance computation,
    as a function of the number of masked positions $|M|$.
    Percentages indicate the fraction of total step time
    spent computing ER.}
    \label{fig:cost}
\end{figure}

Effective resistance requires a Laplacian pseudoinverse on the masked subgraph
at each denoising step. Our dense symmetric eigendecomposition costs
$O(|M|^3)$, compared with $O(|M|^2)$ for thresholding direct attention edges.

\Cref{fig:cost} provides a detailed breakdown of the per-step runtime,
separating model forward pass, general sampler operations (including
attention handling and graph construction), and ER computation.
For fully masked blocks of sizes $32$ and $128$, total step time
increases from approximately $172$ to $192$ ms, while ER computation
accounts for only $0.2\%$ and $1.5\%$ of the respective step times.
Most of the additional latency comes from general sampler operations,
including attention handling and graph construction, which are also
used by direct-attention-based methods such as DAWN and are not
unique to GRID. At $|M|=256$, ER accounts for $5.3\%$ of the
$230$ ms step time.

For substantially larger masked sets, possible
optimizations include computing resistances only for queried pairs,
regularized-inverse formulations on connected graphs, or amortizing the
factorization across decoding steps.

\paragraph{End-to-end evaluation across block sizes.}
We additionally compare Top-1, DAWN, and GRID on LLaDA-8B-Instruct at block sizes $32$, $64$, and $128$ across all four benchmarks. For block size $32$, we retain the original configurations and results from Table~\ref{tab:grid}. For each larger block size, we independently calibrate GRID and DAWN on HumanEval, selecting the configuration with the fewest decoding steps among those achieving at least $90\%$ of Top-1 accuracy at that block size. We then transfer each selected configuration unchanged to the remaining benchmarks. The results are reported in \Cref{tab:block-scaling}.

\begin{table}[t]
\centering
\caption{\textbf{End-to-end comparison across block sizes on LLaDA-8B-Instruct.}
Each entry reports task accuracy (\%), average decoding steps, tokens per second (TPS), and speedup over Top-1 at the same block size. Block-$32$ results use the original paper configurations, while block-$64$ and block-$128$ results use independently calibrated GRID and DAWN configurations.}
\label{tab:block-scaling}
\scriptsize
\setlength{\tabcolsep}{2pt}
\renewcommand{\arraystretch}{1.15}
\resizebox{\textwidth}{!}{%
\begin{tabular}{@{}clcccc@{}}
\toprule
Block & Method
& \shortstack{HumanEval\\Acc. / Steps / TPS / Speedup}
& \shortstack{MBPP\\Acc. / Steps / TPS / Speedup}
& \shortstack{GSM8K\\Acc. / Steps / TPS / Speedup}
& \shortstack{MATH\\Acc. / Steps / TPS / Speedup} \\
\midrule
$32$ & Top-1
& 42.1 / 256 / 5.90 / \fx1.00
& 42.0 / 256 / 2.07 / \fx1.00
& 78.7 / 256 / 2.06 / \fx1.00
& 32.9 / 256 / 2.85 / \fx1.00 \\
& DAWN
& 36.6 / 58.8 / 25.52 / \fx4.33
& 41.3 / 53.7 / 9.93 / \fx4.80
& 77.6 / 55.5 / 9.29 / \fx4.51
& 32.3 / 72.6 / 9.93 / \fx3.48 \\
& \textbf{GRID}
& 37.8 / 49.9 / \textbf{29.11} / \textbf{\fx4.93}
& 42.4 / 43.4 / \textbf{11.34} / \textbf{\fx5.48}
& 78.1 / 47.9 / \textbf{10.67} / \textbf{\fx5.18}
& 32.1 / 62.3 / \textbf{11.46} / \textbf{\fx4.02} \\
\midrule
$64$ & Top-1
& 39.9 / 256 / 5.90 / \fx1.00
& 41.4 / 256 / 2.10 / \fx1.00
& 77.3 / 256 / 2.10 / \fx1.00
& 33.5 / 256 / 2.90 / \fx1.00 \\
& DAWN
& 36.2 / 57.75 / 25.82 / \fx4.38
& 40.5 / 52.56 / 10.11 / \fx4.81
& 78.5 / 54.41 / 9.47 / \fx4.51
& 32.9 / 71.74 / 10.04 / \fx3.46 \\
& \textbf{GRID}
& 36.1 / 52.18 / \textbf{28.54} / \textbf{\fx4.84}
& 41.4 / 45.60 / \textbf{10.96} / \textbf{\fx5.22}
& 77.8 / 48.10 / \textbf{10.61} / \textbf{\fx5.05}
& 32.7 / 64.13 / \textbf{11.12} / \textbf{\fx3.83} \\
\midrule
$128$ & Top-1
& 39.0 / 256 / 5.90 / \fx1.00
& 40.0 / 256 / 2.00 / \fx1.00
& 72.6 / 256 / 2.00 / \fx1.00
& 32.1 / 256 / 2.90 / \fx1.00 \\
& DAWN
& 36.2 / 52.34 / 26.42 / \fx4.48
& 39.1 / 45.14 / 10.94 / \fx5.47
& 72.4 / 49.04 / 10.49 / \fx5.24
& 30.4 / 65.66 / 10.99 / \fx3.79 \\
& \textbf{GRID}
& 36.5 / 44.99 / \textbf{26.80} / \textbf{\fx4.54}
& 40.0 / 40.71 / \textbf{11.35} / \textbf{\fx5.67}
& 72.9 / 44.48 / \textbf{11.37} / \textbf{\fx5.68}
& 31.4 / 58.92 / \textbf{11.96} / \textbf{\fx4.13} \\
\bottomrule
\end{tabular}%
}
\end{table}

The selected GRID configurations $(q_0,\tau_{\mathrm{low}},\delta)$ are $(0.06,0.55,0.05)$ and $(0.01,0.45,0.15)$ for block sizes $64$ and $128$, respectively. The corresponding DAWN configurations $(\tau_{\mathrm{low}},\tau_{\mathrm{edge}},\tau_{\mathrm{induce}})$ are $(0.80,0.03,0.75)$ and $(0.75,0.13,0.70)$. All other implementation settings follow the original evaluation protocol.

As shown in \Cref{tab:block-scaling}, GRID achieves fewer decoding steps and higher throughput than DAWN across all eight new benchmark--block combinations, with broadly comparable accuracy. Its throughput advantage ranges from $8.5\%$ to $12.0\%$ at block size $64$ and from $1.5\%$ to $8.9\%$ at block size $128$. Accuracy can vary with block size for all methods, including Top-1, whose GSM8K accuracy decreases from $78.7\%$ at block size $32$ to $72.6\%$ at block size $128$. The runtime breakdown in \Cref{fig:cost} shows that ER computation remains a small fraction of step latency, with most additional per-step overhead arising from general sampler operations.

\paragraph{Longer outputs.}
ER is computed only over the currently masked positions within
the active decoding block. Therefore, at a fixed block size,
increasing the total generation length requires additional
decoding blocks and steps, but does not increase the graph size
or computational complexity of an individual ER computation.

\section{Extended Related Work}
\label{app:related}

Acceleration methods for MDMs broadly either modify the model or change only
inference-time sampling. Di4C~\citep{hayakawa2025distillation} distills
cross-position correlations. SDTT~\citep{deschenaux2025beyond},
Duo~\citep{sahoo2025duality}, FS-DFM~\citep{monsefi2025fs}, and
dParallel~\citep{chen2025dparallel} train or distill for more parallel or
fewer-step decoding. dUltra~\citep{chen2025dultra} learns an unmasking
planner. These approaches require additional model-specific training, whereas
GRID leaves the base model fixed.

Among inference-time methods, the default sampler~\citep{nie2026large} and
Fast-dLLM~\citep{wu2025fast} use prediction confidence to choose positions to
decode, EB-Sampler~\citep{ben2026accelerated} uses an entropy bound to determine
how many positions to decode, and KLASS~\citep{kim2026klass} and
LEAP~\citep{zhang2026leap} use prediction stability and lookahead,
respectively. DUS~\citep{luxembourg2025plan} instead uses a fixed dilated
schedule based on positional separation. These methods do not explicitly
assess compatibility between positions decoded together.

PUNT~\citep{azangulov2026parallel} temporarily reveals candidate positions and
measures how the remaining masked-position marginals change, requiring
$O(\log |M|)$ additional forward passes per step, while
DEMASK~\citep{ringel2026dependency} trains a predictor from a frozen model's
hidden states. Among attention-based methods, DAPD~\citep{kim2026dapd} forms an
attention-induced Markov random field and selects an independent set of masked
positions, while DAWN~\citep{luo2026dawn} builds an attention dependency graph
with confidence-ordered selection, anchor-guided decoding, and
attention-sink filtering~\citep{xiao2024efficient}. Both use direct attention-derived coupling between masked positions, but differ
in their selection procedure: DAPD ranks candidates using a score combining
prediction confidence with their node degree in the attention graph, whereas
DAWN uses confidence-ordered selection. Our evaluation of DAPD's official
implementation is provided in Appendix~\ref{app:dapd}. CLAD~\citep{qi2026cluster} instead
groups contiguous high-confidence positions into clusters and scores attention
between them. These methods do not explicitly aggregate connectivity through
indirect paths in the attention-derived graph.

\clearpage
\section{Bootstrap Confidence Intervals for End-to-End Evaluation}
\label{app:bootstrap-ci}

We quantify uncertainty in the standard-benchmark results of \Cref{tab:grid} using
10,000 nonparametric bootstrap resamples of benchmark examples, sampled with
replacement. Accuracy is the mean of per-example correctness, while
throughput is recomputed for each resample as the total number of generated
tokens divided by total inference time. The reported intervals are 95\%
percentile bootstrap confidence intervals. For readability, the tables below
show point estimates $\pm$ the half-width of the corresponding interval.
These intervals capture variability across benchmark examples, not hardware
or run-to-run timing variability.

\begin{table}[!htbp]
\centering
\caption{95\% bootstrap confidence intervals for LLaDA-8B-Instruct. Accuracy (\%) and TPS are shown as point estimate $\pm$ confidence-interval half-width.}
\label{tab:ci-llada8b}
\scriptsize
\setlength{\tabcolsep}{3pt}
\renewcommand{\arraystretch}{1.12}
\resizebox{\linewidth}{!}{%
\begin{tabular}{@{}l*{8}{c}@{}}
\toprule
Method & \multicolumn{2}{c}{HumanEval} & \multicolumn{2}{c}{MBPP} & \multicolumn{2}{c}{GSM8K} & \multicolumn{2}{c}{MATH} \\
\cmidrule(lr){2-3}\cmidrule(lr){4-5}\cmidrule(lr){6-7}\cmidrule(lr){8-9}
& Acc (\%) & TPS & Acc (\%) & TPS & Acc (\%) & TPS & Acc (\%) & TPS\\
\midrule
Top-1 & $42.1\pm7.3$ & $5.899\pm0.117$ & $42.0\pm4.4$ & $2.073\pm0.089$ & $78.7\pm2.2$ & $2.064\pm0.025$ & $32.9\pm1.3$ & $2.854\pm0.009$ \\
EB-Sampler & $37.2\pm7.3$ & $25.386\pm1.254$ & $41.0\pm4.4$ & $10.114\pm0.372$ & $78.2\pm2.2$ & $9.154\pm0.138$ & $32.6\pm1.3$ & $9.995\pm0.080$ \\
Fast-dLLM & $37.8\pm7.3$ & $26.038\pm1.396$ & $42.0\pm4.4$ & $10.230\pm0.364$ & $78.5\pm2.2$ & $9.594\pm0.163$ & $32.0\pm1.3$ & $10.187\pm0.090$ \\
KLASS & $39.6\pm7.3$ & $14.495\pm0.656$ & $41.0\pm4.3$ & $5.816\pm0.188$ & $74.6\pm2.4$ & $5.186\pm0.078$ & $31.6\pm1.3$ & $6.059\pm0.043$ \\
DAWN & $36.6\pm7.3$ & $25.523\pm1.435$ & $41.3\pm4.4$ & $9.933\pm0.308$ & $77.6\pm2.3$ & $9.290\pm0.155$ & $32.3\pm1.3$ & $9.934\pm0.091$ \\
CLAD & $37.8\pm7.3$ & $25.273\pm1.327$ & $41.6\pm4.3$ & $9.920\pm0.362$ & $79.3\pm2.2$ & $9.301\pm0.154$ & $31.7\pm1.3$ & $9.906\pm0.088$ \\
PUNT & $39.6\pm7.6$ & $5.546\pm0.236$ & $39.8\pm4.3$ & $2.112\pm0.075$ & $75.9\pm2.3$ & $1.936\pm0.026$ & $33.3\pm1.3$ & $2.290\pm0.013$ \\
\textbf{GRID (ours)} & $37.8\pm7.3$ & $29.107\pm1.487$ & $42.4\pm4.4$ & $11.340\pm0.507$ & $78.1\pm2.3$ & $10.667\pm0.161$ & $32.1\pm1.3$ & $11.461\pm0.097$ \\
\bottomrule
\end{tabular}%
}
\end{table}

\begin{table}[!htbp]
\centering
\caption{95\% bootstrap confidence intervals for LLaDA-1.5. Accuracy (\%) and TPS are shown as point estimate $\pm$ confidence-interval half-width.}
\label{tab:ci-llada15}
\scriptsize
\setlength{\tabcolsep}{3pt}
\renewcommand{\arraystretch}{1.12}
\resizebox{\linewidth}{!}{%
\begin{tabular}{@{}l*{8}{c}@{}}
\toprule
Method & \multicolumn{2}{c}{HumanEval} & \multicolumn{2}{c}{MBPP} & \multicolumn{2}{c}{GSM8K} & \multicolumn{2}{c}{MATH} \\
\cmidrule(lr){2-3}\cmidrule(lr){4-5}\cmidrule(lr){6-7}\cmidrule(lr){8-9}
& Acc (\%) & TPS & Acc (\%) & TPS & Acc (\%) & TPS & Acc (\%) & TPS\\
\midrule
Top-1 & $43.9\pm7.3$ & $6.027\pm0.110$ & $42.6\pm4.3$ & $2.247\pm0.080$ & $82.0\pm2.0$ & $2.075\pm0.025$ & $34.8\pm1.3$ & $2.866\pm0.008$ \\
EB-Sampler & $37.2\pm7.3$ & $26.494\pm1.348$ & $40.2\pm4.2$ & $10.382\pm0.392$ & $80.7\pm2.2$ & $9.305\pm0.140$ & $33.4\pm1.3$ & $10.362\pm0.081$ \\
Fast-dLLM & $36.6\pm7.3$ & $27.747\pm1.497$ & $42.0\pm4.3$ & $10.546\pm0.430$ & $81.2\pm2.1$ & $9.699\pm0.169$ & $33.1\pm1.3$ & $10.560\pm0.098$ \\
KLASS & $37.8\pm7.3$ & $14.648\pm0.592$ & $42.8\pm4.3$ & $5.860\pm0.168$ & $78.4\pm2.2$ & $5.264\pm0.078$ & $31.7\pm1.3$ & $6.163\pm0.043$ \\
DAWN & $38.4\pm7.3$ & $26.594\pm1.456$ & $41.9\pm4.3$ & $10.240\pm0.309$ & $81.3\pm2.1$ & $9.425\pm0.162$ & $33.1\pm1.3$ & $10.314\pm0.095$ \\
CLAD & $37.8\pm7.3$ & $27.354\pm1.496$ & $41.6\pm4.3$ & $10.192\pm0.419$ & $80.6\pm2.2$ & $9.410\pm0.160$ & $32.7\pm1.3$ & $10.288\pm0.092$ \\
PUNT & $40.9\pm7.6$ & $5.603\pm0.228$ & $41.0\pm4.4$ & $2.201\pm0.065$ & $79.8\pm2.2$ & $1.951\pm0.025$ & $33.4\pm1.3$ & $2.296\pm0.013$ \\
\textbf{GRID (ours)} & $40.2\pm7.3$ & $29.306\pm1.571$ & $40.8\pm4.3$ & $11.335\pm0.448$ & $81.1\pm2.1$ & $10.298\pm0.167$ & $33.0\pm1.3$ & $11.246\pm0.101$ \\
\bottomrule
\end{tabular}%
}
\end{table}

\begin{table}[!htbp]
\centering
\caption{95\% bootstrap confidence intervals for Dream-v0-Instruct-7B. Accuracy (\%) and TPS are shown as point estimate $\pm$ confidence-interval half-width.}
\label{tab:ci-dream}
\scriptsize
\setlength{\tabcolsep}{3pt}
\renewcommand{\arraystretch}{1.12}
\resizebox{\linewidth}{!}{%
\begin{tabular}{@{}l*{8}{c}@{}}
\toprule
Method & \multicolumn{2}{c}{HumanEval} & \multicolumn{2}{c}{MBPP} & \multicolumn{2}{c}{GSM8K} & \multicolumn{2}{c}{MATH} \\
\cmidrule(lr){2-3}\cmidrule(lr){4-5}\cmidrule(lr){6-7}\cmidrule(lr){8-9}
& Acc (\%) & TPS & Acc (\%) & TPS & Acc (\%) & TPS & Acc (\%) & TPS\\
\midrule
Top-1 & $60.4\pm7.3$ & $3.585\pm0.277$ & $55.3\pm4.4$ & $0.678\pm0.046$ & $78.6\pm2.2$ & $1.419\pm0.033$ & $38.3\pm1.4$ & $2.425\pm0.024$ \\
EB-Sampler & $54.3\pm7.3$ & $12.870\pm0.829$ & $51.8\pm4.4$ & $5.463\pm0.291$ & $78.5\pm2.2$ & $6.247\pm0.085$ & $38.1\pm1.4$ & $7.757\pm0.053$ \\
Fast-dLLM & $57.3\pm7.3$ & $11.945\pm0.781$ & $54.4\pm4.4$ & $5.130\pm0.281$ & $77.9\pm2.3$ & $5.877\pm0.084$ & $38.2\pm1.4$ & $7.243\pm0.050$ \\
KLASS & $58.5\pm7.3$ & $6.480\pm0.258$ & $59.6\pm4.2$ & $3.162\pm0.089$ & $75.0\pm2.4$ & $3.088\pm0.031$ & $35.2\pm1.3$ & $3.783\pm0.018$ \\
DAWN & $54.3\pm7.9$ & $13.669\pm0.884$ & $52.9\pm4.3$ & $6.213\pm0.307$ & $77.0\pm2.2$ & $6.665\pm0.102$ & $37.8\pm1.3$ & $8.314\pm0.063$ \\
CLAD & $54.3\pm7.6$ & $14.592\pm0.873$ & $52.9\pm4.3$ & $6.665\pm0.308$ & $76.4\pm2.3$ & $7.314\pm0.112$ & $36.9\pm1.3$ & $9.181\pm0.072$ \\
PUNT & $54.3\pm7.6$ & $3.330\pm0.149$ & $56.8\pm4.4$ & $1.402\pm0.062$ & $76.1\pm2.3$ & $1.639\pm0.021$ & $37.2\pm1.4$ & $1.938\pm0.013$ \\
\textbf{GRID (ours)} & $55.5\pm7.6$ & $15.250\pm0.843$ & $56.5\pm4.3$ & $6.709\pm0.290$ & $77.0\pm2.2$ & $7.613\pm0.109$ & $37.2\pm1.3$ & $9.815\pm0.074$ \\
\bottomrule
\end{tabular}%
}
\end{table}

\begin{table}[!htbp]
\centering
\caption{95\% bootstrap confidence intervals for LLaDA 2 Mini. Accuracy (\%) and TPS are shown as point estimate $\pm$ confidence-interval half-width.}
\label{tab:ci-llada2}
\scriptsize
\setlength{\tabcolsep}{3pt}
\renewcommand{\arraystretch}{1.12}
\resizebox{\linewidth}{!}{%
\begin{tabular}{@{}l*{8}{c}@{}}
\toprule
Method & \multicolumn{2}{c}{HumanEval} & \multicolumn{2}{c}{MBPP} & \multicolumn{2}{c}{GSM8K} & \multicolumn{2}{c}{MATH} \\
\cmidrule(lr){2-3}\cmidrule(lr){4-5}\cmidrule(lr){6-7}\cmidrule(lr){8-9}
& Acc (\%) & TPS & Acc (\%) & TPS & Acc (\%) & TPS & Acc (\%) & TPS\\
\midrule
Top-1 & $77.4\pm6.4$ & $1.189\pm0.008$ & $68.3\pm4.1$ & $0.908\pm0.010$ & $92.3\pm1.4$ & $0.844\pm0.004$ & $42.7\pm1.4$ & $0.966\pm0.002$ \\
EB-Sampler & $74.4\pm6.7$ & $3.771\pm0.238$ & $63.5\pm4.2$ & $2.439\pm0.093$ & $90.8\pm1.6$ & $2.056\pm0.036$ & $42.3\pm1.3$ & $2.740\pm0.026$ \\
Fast-dLLM & $75.6\pm6.4$ & $3.652\pm0.223$ & $67.5\pm4.0$ & $2.342\pm0.090$ & $92.0\pm1.5$ & $1.834\pm0.028$ & $42.3\pm1.4$ & $2.533\pm0.025$ \\
KLASS & $73.8\pm6.7$ & $2.505\pm0.110$ & $63.7\pm4.2$ & $1.708\pm0.048$ & $91.0\pm1.6$ & $1.505\pm0.019$ & $41.5\pm1.4$ & $1.902\pm0.014$ \\
DAWN & $73.8\pm6.7$ & $3.769\pm0.252$ & $64.9\pm4.2$ & $2.501\pm0.109$ & $91.3\pm1.5$ & $2.037\pm0.037$ & $42.2\pm1.4$ & $2.747\pm0.029$ \\
CLAD & $75.0\pm6.7$ & $3.629\pm0.237$ & $66.3\pm4.1$ & $2.342\pm0.096$ & $91.4\pm1.5$ & $1.865\pm0.031$ & $42.1\pm1.4$ & $2.583\pm0.026$ \\
PUNT & $76.8\pm6.4$ & $1.030\pm0.045$ & $67.1\pm4.1$ & $0.655\pm0.019$ & $90.9\pm1.6$ & $0.601\pm0.007$ & $42.1\pm1.4$ & $0.743\pm0.006$ \\
\textbf{GRID (ours)} & $76.8\pm6.4$ & $4.652\pm0.301$ & $65.1\pm4.1$ & $2.803\pm0.128$ & $91.7\pm1.5$ & $2.259\pm0.040$ & $41.9\pm1.4$ & $3.102\pm0.033$ \\
\bottomrule
\end{tabular}%
}
\end{table}

\FloatBarrier
\paragraph{Paired GRID--baseline comparisons.}
For each model--benchmark setting, we compare GRID against the non-GRID sampler
with the highest measured TPS in \Cref{tab:grid}. We resample the same shared
benchmark examples for both methods and calculate the relative TPS gain,
$100(\mathrm{TPS}_{\mathrm{GRID}}/\mathrm{TPS}_{\mathrm{baseline}}-1)$, and accuracy
difference in percentage points. The fastest observed competing sampler is
held fixed within each bootstrap comparison. For each benchmark, the summary
below aggregates throughput ratios using the geometric mean across four models
and accuracy differences using the arithmetic mean.

\begin{table}[!htbp]
\centering
\caption{Paired 95\% bootstrap intervals for GRID's relative TPS gain (\%)
    over the fastest non-GRID sampler in each model--benchmark setting.
    Entries show point estimate $[\mathrm{lower},\mathrm{upper}]$.}
\label{tab:ci-paired-settings}
\scriptsize
\setlength{\tabcolsep}{5pt}
\resizebox{\linewidth}{!}{%
\begin{tabular}{@{}lcccc@{}}
\toprule
Model & HumanEval & MBPP & GSM8K & MATH \\
\midrule
LLaDA-8B-Instruct & $+11.8\,[+7.6,+15.7]$ & $+10.9\,[+7.6,+14.0]$ & $+11.2\,[+10.1,+12.2]$ & $+12.5\,[+11.9,+13.1]$ \\
LLaDA-1.5 & $+5.6\,[+2.8,+8.4]$ & $+7.5\,[+4.9,+10.0]$ & $+6.2\,[+5.2,+7.1]$ & $+6.5\,[+6.0,+7.0]$ \\
Dream & $+4.5\,[+1.2,+7.7]$ & $+0.7\,[-2.2,+3.2]$ & $+4.1\,[+3.3,+4.9]$ & $+6.9\,[+6.4,+7.4]$ \\
LLaDA 2 Mini & $+23.4\,[+19.5,+27.3]$ & $+12.1\,[+9.2,+15.1]$ & $+9.9\,[+8.8,+11.0]$ & $+12.9\,[+12.4,+13.4]$ \\
\bottomrule
\end{tabular}%
}
\end{table}

\begin{table}[!htbp]
\centering
\caption{Benchmark-level paired 95\% bootstrap confidence intervals comparing GRID
with the fastest non-GRID sampler in each model--benchmark setting. The
reported gains are those summarized in \Cref{fig:teaser}(c). Accuracy differences
are in percentage points (pp).}
\label{tab:ci-paired-summary}
\small
\setlength{\tabcolsep}{6pt}
\begin{tabular}{@{}lcccc@{}}
\toprule
Benchmark & TPS gain & 95\% CI & $\Delta$Acc (pp) & 95\% CI (pp) \\
\midrule
HumanEval & $+11.1\%$ & $[+9.3,+12.8]\%$ & $+1.80$ & $[-0.8,+4.4]$ \\
MBPP & $+7.6\%$ & $[+6.3,+9.1]\%$ & $+0.75$ & $[-0.6,+2.1]$ \\
GSM8K & $+7.8\%$ & $[+7.3,+8.3]\%$ & $+0.25$ & $[-0.6,+1.1]$ \\
MATH & $+9.6\%$ & $[+9.4,+9.9]\%$ & $-0.02$ & $[-0.5,+0.4]$ \\
\bottomrule
\end{tabular}
\end{table}

GRID's paired TPS improvement has a strictly positive 95\% confidence
interval in 15 of the 16 individual model--benchmark comparisons; the exception
is Dream/MBPP, where the measured gain is small. Across all four benchmarks,
the mean throughput improvement also has a strictly positive interval. No
individual comparison exhibits a negative accuracy difference whose 95\%
confidence interval excludes zero. This does not establish statistical
equivalence in accuracy, particularly on smaller benchmarks.

\FloatBarrier

\section{Accuracy-Controlled Throughput Comparison}
\label{app:matched-tps}

To further assess throughput at comparable accuracy, we evaluate GRID against four competitive baselines (EB-Sampler, Fast-dLLM, DAWN, and CLAD) on LLaDA-8B-Instruct. For each baseline and benchmark, we retain its original configuration or calibrate it to achieve accuracy as close as possible to GRID's, from below. This comparison favors the baselines: they may operate at lower accuracy and receive benchmark-specific calibration, while GRID retains its original configuration, calibrated once on HumanEval and transferred unchanged across all four benchmarks.

\begin{table}[t]
\centering
\caption{\textbf{Accuracy-controlled throughput comparison on LLaDA-8B-Instruct.}
Each entry reports accuracy (\%) / average decoding steps / TPS. Baselines use their original configurations or benchmark-specific calibration targeting GRID's accuracy from below. GRID uses its original configuration across all benchmarks.}
\label{tab:matched-tps}
\scriptsize
\setlength{\tabcolsep}{4pt}
\renewcommand{\arraystretch}{1.15}
\begin{tabular}{@{}lcccc@{}}
\toprule
Method & HumanEval & MBPP & GSM8K & MATH \\
\midrule
EB-Sampler
& 37.2 / 59.5 / 25.39
& 41.0 / 52.6 / 10.11
& 78.1 / 56.8 / 9.30
& 32.1 / 67.6 / 10.80 \\
Fast-dLLM
& 37.8 / 58.7 / 26.04
& 42.0 / 51.5 / 10.23
& 78.1 / 53.1 / 10.00
& 32.0 / 71.8 / 10.19 \\
DAWN
& 36.6 / 58.8 / 25.52
& 41.3 / 53.7 / 9.93
& 77.6 / 55.5 / 9.29
& 32.1 / 70.1 / 10.30 \\
CLAD
& 37.8 / 60.0 / 25.27
& 41.6 / 52.7 / 9.92
& 77.5 / 50.9 / 10.10
& 31.7 / 72.8 / 9.91 \\
\midrule
\textbf{GRID (ours)}
& 37.8 / 49.9 / \textbf{29.11}
& 42.4 / 43.4 / \textbf{11.34}
& 78.1 / 47.9 / \textbf{10.67}
& 32.1 / 62.3 / \textbf{11.46} \\
\bottomrule
\end{tabular}
\end{table}

GRID achieves the highest throughput on all four benchmarks, improving over the fastest competing baseline by 11.8\%, 10.9\%, 5.6\%, and 6.1\% on HumanEval, MBPP, GSM8K, and MATH, respectively. These results show that GRID's throughput advantage persists even when the baselines are allowed benchmark-specific calibration and operate at equal or lower accuracy. KLASS and PUNT are omitted from this focused analysis because their reported throughput in \Cref{tab:grid} is substantially lower.

\FloatBarrier

\end{document}